\documentclass[10pt,twocolumn,letterpaper]{article}

\input{glyphtounicode}

\pdfglyphtounicode{angbracketleftBig}{27E8 FE02}
\pdfglyphtounicode{angbracketleftBigg}{27E8 FE04}
\pdfglyphtounicode{angbracketleftbig}{27E8 FE01}
\pdfglyphtounicode{angbracketleftbigg}{27E8 FE03}
\pdfglyphtounicode{angbracketrightBig}{27E9 FE02}
\pdfglyphtounicode{angbracketrightBigg}{27E9 FE04}
\pdfglyphtounicode{angbracketrightbig}{27E9 FE01}
\pdfglyphtounicode{angbracketrightbigg}{27E9 FE03}
\pdfglyphtounicode{arrowbt}{2193}
\pdfglyphtounicode{arrowdblbt}{21D3}
\pdfglyphtounicode{arrowdbltp}{21D1}
\pdfglyphtounicode{arrowhookleft}{21AA}
\pdfglyphtounicode{arrowhookright}{21A9}
\pdfglyphtounicode{arrowtp}{2191}
\pdfglyphtounicode{arrowvertex}{23D0}
\pdfglyphtounicode{arrowvertexdbl}{20E6}
\pdfglyphtounicode{backslashBig}{005C FE02}
\pdfglyphtounicode{backslashBigg}{005C FE04}
\pdfglyphtounicode{backslashbig}{005C FE01}
\pdfglyphtounicode{backslashbigg}{005C FE03}
\pdfglyphtounicode{braceex}{23AA}
\pdfglyphtounicode{bracehtipdownleft}{23DF}
\pdfglyphtounicode{bracehtipdownright}{23DF}
\pdfglyphtounicode{bracehtipupleft}{23DE}
\pdfglyphtounicode{bracehtipupright}{23DE}
\pdfglyphtounicode{braceleftBig}{007B FE02}
\pdfglyphtounicode{braceleftBigg}{007B FE04}
\pdfglyphtounicode{braceleftbig}{007B FE01}
\pdfglyphtounicode{braceleftbigg}{007B FE03}
\pdfglyphtounicode{braceleftbt}{23A9}
\pdfglyphtounicode{braceleftmid}{23A8}
\pdfglyphtounicode{bracelefttp}{23A7}
\pdfglyphtounicode{bracerightBig}{007D FE02}
\pdfglyphtounicode{bracerightBigg}{007D FE04}
\pdfglyphtounicode{bracerightbig}{007D FE01}
\pdfglyphtounicode{bracerightbigg}{007D FE03}
\pdfglyphtounicode{bracerightbt}{23AD}
\pdfglyphtounicode{bracerightmid}{23AC}
\pdfglyphtounicode{bracerighttp}{23AB}
\pdfglyphtounicode{bracketleftBig}{005B FE02}
\pdfglyphtounicode{bracketleftBigg}{005B FE04}
\pdfglyphtounicode{bracketleftbig}{005B FE01}
\pdfglyphtounicode{bracketleftbigg}{005B FE03}
\pdfglyphtounicode{bracketleftbt}{23A3}
\pdfglyphtounicode{bracketleftex}{23A2}
\pdfglyphtounicode{bracketlefttp}{23A1}
\pdfglyphtounicode{bracketrightBig}{005D FE02}
\pdfglyphtounicode{bracketrightBigg}{005D FE04}
\pdfglyphtounicode{bracketrightbig}{005D FE01}
\pdfglyphtounicode{bracketrightbigg}{005D FE03}
\pdfglyphtounicode{bracketrightbt}{23A6}
\pdfglyphtounicode{bracketrightex}{23A5}
\pdfglyphtounicode{bracketrighttp}{23A4}
\pdfglyphtounicode{ceilingleftBig}{2308 FE02}
\pdfglyphtounicode{ceilingleftBigg}{2308 FE04}
\pdfglyphtounicode{ceilingleftbig}{2308 FE01}
\pdfglyphtounicode{ceilingleftbigg}{2308 FE03}
\pdfglyphtounicode{ceilingrightBig}{2309 FE02}
\pdfglyphtounicode{ceilingrightBigg}{2309 FE04}
\pdfglyphtounicode{ceilingrightbig}{2309 FE01}
\pdfglyphtounicode{ceilingrightbigg}{2309 FE03}
\pdfglyphtounicode{circledotdisplay}{2A00 FE02}
\pdfglyphtounicode{circledottext}{2A00 FE01}
\pdfglyphtounicode{circlemultiplydisplay}{2A02 FE02}
\pdfglyphtounicode{circlemultiplytext}{2A02 FE01}
\pdfglyphtounicode{circleplusdisplay}{2A01 FE02}
\pdfglyphtounicode{circleplustext}{2A01 FE01}
\pdfglyphtounicode{contintegraldisplay}{222E FE02}
\pdfglyphtounicode{contintegraltext}{222E FE01}
\pdfglyphtounicode{coproductdisplay}{2210 FE02}
\pdfglyphtounicode{coproducttext}{2210 FE01}
\pdfglyphtounicode{floorleftBig}{230A FE02}
\pdfglyphtounicode{floorleftBigg}{230A FE04}
\pdfglyphtounicode{floorleftbig}{230A FE01}
\pdfglyphtounicode{floorleftbigg}{230A FE03}
\pdfglyphtounicode{floorrightBig}{230B FE02}
\pdfglyphtounicode{floorrightBigg}{230B FE04}
\pdfglyphtounicode{floorrightbig}{230B FE01}
\pdfglyphtounicode{floorrightbigg}{230B FE03}
\pdfglyphtounicode{hatwide}{02C6 FE01}
\pdfglyphtounicode{hatwider}{02C6 FE02}
\pdfglyphtounicode{hatwidest}{02C6 FE03}
\pdfglyphtounicode{integraldisplay}{222B FE02}
\pdfglyphtounicode{integraltext}{222B FE01}
\pdfglyphtounicode{intersectiondisplay}{22C2 FE02}
\pdfglyphtounicode{intersectiontext}{22C2 FE01}
\pdfglyphtounicode{logicalanddisplay}{22C0 FE02}
\pdfglyphtounicode{logicalandtext}{22C0 FE01}
\pdfglyphtounicode{logicalordisplay}{22C1 FE02}
\pdfglyphtounicode{logicalortext}{22C1 FE01}
\pdfglyphtounicode{mapsto}{21A6}
\pdfglyphtounicode{parenleftBig}{0028 FE02}
\pdfglyphtounicode{parenleftBigg}{0028 FE04}
\pdfglyphtounicode{parenleftbig}{0028 FE01}
\pdfglyphtounicode{parenleftbigg}{0028 FE03}
\pdfglyphtounicode{parenleftbt}{239D}
\pdfglyphtounicode{parenleftex}{239C}
\pdfglyphtounicode{parenlefttp}{239B}
\pdfglyphtounicode{parenrightBig}{0029 FE02}
\pdfglyphtounicode{parenrightBigg}{0029 FE04}
\pdfglyphtounicode{parenrightbig}{0029 FE01}
\pdfglyphtounicode{parenrightbigg}{0029 FE03}
\pdfglyphtounicode{parenrightbt}{23A0}
\pdfglyphtounicode{parenrightex}{239F}
\pdfglyphtounicode{parenrighttp}{239E}
\pdfglyphtounicode{productdisplay}{220F FE02}
\pdfglyphtounicode{producttext}{220F FE01}
\pdfglyphtounicode{radicalBig}{221A FE02}
\pdfglyphtounicode{radicalBigg}{221A FE04}
\pdfglyphtounicode{radicalbig}{221A FE01}
\pdfglyphtounicode{radicalbigg}{221A FE03}
\pdfglyphtounicode{radicalbt}{23B7}
\pdfglyphtounicode{radicaltp}{231C}
\pdfglyphtounicode{radicalvertex}{20D3}
\pdfglyphtounicode{slashBig}{002F FE02}
\pdfglyphtounicode{slashBigg}{002F FE04}
\pdfglyphtounicode{slashbig}{002F FE01}
\pdfglyphtounicode{slashbigg}{002F FE03}
\pdfglyphtounicode{summationdisplay}{2211 FE02}
\pdfglyphtounicode{summationtext}{2211 FE01}
\pdfglyphtounicode{tie}{2040}
\pdfglyphtounicode{tildewide}{02DC FE01}
\pdfglyphtounicode{tildewider}{02DC FE02}
\pdfglyphtounicode{tildewidest}{02DC FE03}
\pdfglyphtounicode{uniondisplay}{22C3 FE02}
\pdfglyphtounicode{unionmultidisplay}{2A04 FE02}
\pdfglyphtounicode{unionmultitext}{2A04 FE01}
\pdfglyphtounicode{unionsqdisplay}{2A06 FE02}
\pdfglyphtounicode{unionsqtext}{2A06 FE01}
\pdfglyphtounicode{uniontext}{22C3 FE01}
\pdfglyphtounicode{vextenddouble}{20E6}
\pdfglyphtounicode{vextendsingle}{20D3}

\usepackage[pagenumbers]{cvpr}

\usepackage{tikz}
\usetikzlibrary{arrows.meta,positioning,calc,fit,backgrounds,shapes.geometric}
\usepackage{multirow}
\usepackage{colortbl}
\definecolor{rone}{HTML}{2A78D6}
\definecolor{eone}{HTML}{EB6834}



\definecolor{cvprblue}{rgb}{0.21,0.49,0.74}
\usepackage[pagebackref,breaklinks,colorlinks,allcolors=cvprblue]{hyperref}

\def\confName{CVPR}
\def\confYear{2027}

\title{Geometry-Conditioned Post-Training: Teaching Diffusion Priors to Use Exact Measurement Geometry in Inverse Problems}

\author{Xin Zhao$^{1,2}$\quad Nico Scherf$^{3,4,5}$\quad Robert Trampel$^{1}$\quad Kerrin J. Pine$^{1}$\quad Nikolaus Weiskopf$^{1,6,7}$\\[1pt]
\parbox{\dimexpr\textwidth-2\tabcolsep\relax}{\centering\normalfont\footnotesize\linespread{0.92}\selectfont
$^{1}$Department of Neurophysics, Max Planck Institute for Human Cognitive and Brain Sciences, Leipzig, Germany\quad
$^{2}$International Max Planck Research School on Cognitive NeuroImaging, Leipzig, Germany\quad
$^{3}$Methods and Development Group Neural Data Science and Statistical Computing, Max Planck Institute for Human Cognitive and Brain Sciences, Leipzig, Germany\quad
$^{4}$Center for Scalable Data Analytics and Artificial Intelligence (ScaDS.AI), Dresden/Leipzig, Germany\quad
$^{5}$Leipzig University, Leipzig, Germany\quad
$^{6}$Felix Bloch Institute for Solid State Physics, Faculty of Physics and Earth System Sciences, Leipzig University, Leipzig, Germany\quad
$^{7}$Functional Imaging Laboratory, Department of Imaging Neuroscience, UCL Queen Square Institute of Neurology, University College London, London, UK\\[1pt]
{\small\ttfamily zhaox@cbs.mpg.de}}}

\begin{document}
\maketitle
\begin{abstract}
Pretrained diffusion models provide powerful image priors for inverse problems, 
but training-free methods often require expensive sampling for each new observation. 
Exact Posterior Score (EPS) offers an alternative: 
it reformulates linear inverse problems with Gaussian measurement noise 
as a denoising task with an exact training target, 
enabling a pretrained diffusion model to be post-trained and reused across operators. 
However, an exact learning objective alone does not guarantee efficient adaptation. 
A pretrained denoiser must still learn to exploit the constraints imposed by each operator, 
particularly under limited post-training and sampling budgets. 
We propose geometry-conditioned post-training, 
which uses known measurement geometry to guide both network computation and the allocation of prediction and supervision. 
A lightweight residual branch applies the full normalized EPS covariance to backbone features, 
while a dedicated head learns to recover image content along selected modes under direct supervision. 
An orthogonal output decomposition assigns the selected modes to the head and preserves the backbone prediction elsewhere. 
The resulting restoration model serves 5 operator families without operator-specific fine-tuning. 
On FFHQ and ImageNet, our 5-step model achieves higher PSNR than matched-exposure EPS fine-tuning 
and 6 training-free solvers at their evaluated inference budgets, with lower online latency than the latter.
After seeing only 1 million training images,
its 5-step PSNR already exceeds that of EPS
fine-tuning trained for 3 million images and
evaluated at 20 steps on both datasets.
Code and trained models are available at
\url{https://github.com/TtoastXin/geometry-conditioned-post-training}.
\end{abstract}

\vfill
\section{Introduction}
\label{sec:intro}

\begin{figure*}[t]
\centering
\includegraphics[width=\textwidth]{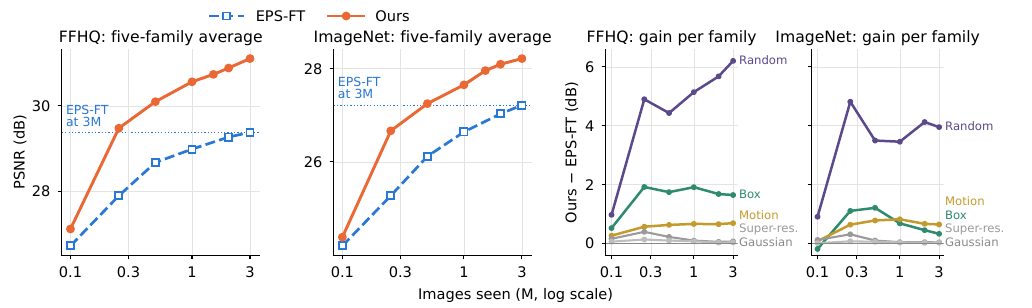}

\caption{Learning efficiency of geometry-conditioned post-training.
Our model exceeds the PSNR that EPS fine-tuning reaches after 3M images
after only 0.25M images on FFHQ and matches it after 0.5M on ImageNet.
Curves show five-step restoration PSNR versus cumulative
training images seen on the development set.
Left: family-average PSNR, with dotted lines marking
EPS-FT performance after 3M images.
Right: PSNR gains over EPS-FT in each operator family
at matched training exposure.}

\label{fig:curves}
\end{figure*}

Pretrained diffusion models provide powerful image priors for inverse problems such as deblurring, super-resolution, and inpainting~\cite{sohldickstein2015thermo,ho2020ddpm,song2021sde,chung2023dps,kawar2022ddrm,daras2024survey}. 
Training-free methods such as DPS, DDRM, DiffPIR, and DAPS keep the pretrained model fixed and incorporate measurements during sampling, allowing them to handle a range of operators without additional training~\cite{chung2023dps,kawar2022ddrm,zhu2023diffpir,zhang2025daps}. 
However, this flexibility comes with a recurring computational cost. Each new measurement requires a separate sampling run, often involving many network evaluations and sometimes backpropagation through the network~\cite{chung2023dps,chung2022mcg,song2023pigdm}. 
Post-training offers a complementary route by adapting the pretrained model once and reusing it to restore subsequent measurements with fewer sampling steps. 
This approach becomes particularly attractive if the adapted model can serve different measurement operators without further fine-tuning.

For linear inverse problems with Gaussian measurement noise, Exact Posterior Score (EPS)~\cite{mammadov2026eps} provides a precise mathematical formulation for such post-training. 
It combines the diffusion state and the measurement into a denoising query with an analytically known, operator-dependent Gaussian corruption covariance. 
This construction identifies the exact conditional denoising target and allows supervised training pairs to be generated directly from clean images and known operators.
EPS also shows that a single fine-tuned denoiser can serve multiple operators. 
However, knowing exactly what to learn does not mean that a pretrained diffusion model can learn it efficiently. 
A pretrained diffusion model learns to denoise isotropic Gaussian noise indexed by a scalar noise level, while the EPS task spans anisotropic, operator-dependent noise covariances with different directional structures. 
The challenge is to make effective use of this exact measurement geometry under a limited post-training budget, so that a pretrained diffusion model can deliver accurate, few-step restoration across operators.

The EPS covariance carries more information than a scalar noise level or a pixel-wise variance map.
It describes the direction-dependent corruption remaining in 
the EPS query after incorporating the measurements,
and this structure depends on the operator.
For pixel masking, it is diagonal in pixel space, while for circular blur it is diagonal in the Fourier domain.
In the latter case, its pixel-space diagonal is constant
even though the effective corruption variance varies
across Fourier frequencies.
A pixel-wise variance map alone therefore cannot capture the full directional structure of the measurement geometry.
This motivates incorporating the known covariance directly into the network's computation.

However, making the covariance part of the network's computation does not ensure that all image components are learned efficiently. 
In inpainting, an incorrect estimate of the mean color can shift an entire missing region. 
In motion deblurring, errors in poorly measured Fourier components can leave structured artifacts across the image. 
The image-wide denoising loss penalizes these errors, but the network must learn to correct them alongside all other image details. 
The known measurement geometry provides a useful inductive bias: it allows us to identify these modes in advance and supervise their recovery directly, 
helping the network learn the corresponding restoration behavior more efficiently.

We propose \emph{geometry-conditioned post-training},
which uses known measurement geometry to guide both
network computation and the allocation of prediction
and supervision.
\emph{Geometry-aware computation} applies the full
normalized covariance to intermediate features through
a lightweight residual branch, allowing the denoiser
to account for operator-dependent directional constraints.
\emph{Geometry-guided mode learning} uses the known
operator and reference statistics to select image modes
whose content is learned by a dedicated prediction head
under direct supervision.
An orthogonal output decomposition assigns these modes
to the head and preserves the backbone prediction elsewhere.
Starting from an unconditional pretrained diffusion prior,
we jointly post-train the complete model and reuse one
checkpoint across operators within each image domain.

Across 5 operator families, our model restores FFHQ
and ImageNet images with just 5 denoiser evaluations.
At the same post-training exposure of 3 million images,
it improves family-average peak signal-to-noise ratio
(PSNR) over multi-operator EPS fine-tuning by
1.76\,dB on FFHQ and 1.03\,dB on ImageNet.
After seeing only 1 million training images,
our 5-step model already achieves higher PSNR than
EPS fine-tuning trained for 3 million images and
evaluated at 20 steps on both datasets.
It also achieves 1.4--4.6\,dB higher family-average
PSNR on FFHQ and 1.8--5.3\,dB on ImageNet than
6 training-free solvers at their evaluated inference
budgets, while requiring less online computation time
(\cref{tab:main,fig:quality-time}).
Post-training to 3 million images requires
14.1 and 47.6 GPU-hours on FFHQ and ImageNet,
respectively.
Learning curves show faster acquisition of restoration
quality, while matched ablations support the roles of
geometry-aware computation and mode supervision
(\cref{fig:curves,tab:ablation}).
\section{Related Work}
\label{sec:related}

\paragraph{Training-free diffusion solvers.}
Training-free methods incorporate measurements during sampling while keeping the pretrained diffusion prior fixed~\cite{song2022medical,chung2022mcg,mardani2024reddiff,rout2023psld}.
DPS~\cite{chung2023dps} uses approximate likelihood gradients to guide sampling, while $\Pi$GDM~\cite{song2023pigdm} estimates conditional scores using pseudoinverse guidance.
For linear inverse problems, DDRM~\cite{kawar2022ddrm} exploits the singular-value structure of the operator, and DDNM~\cite{wang2023ddnm} uses a range/null-space decomposition.
DiffPIR~\cite{zhu2023diffpir} combines diffusion sampling with plug-and-play restoration, while DAPS~\cite{zhang2025daps} uses decoupled noise annealing and FAST-DIPS~\cite{kim2026fastdips} employs analytic updates and measurement-space constraints to improve inference efficiency.

\paragraph{Learning-based restoration.}
Learning-based methods train restoration models using degraded images and their clean targets~\cite{saharia2023sr3,liu2023i2sb,delbracio2023indi,chung2023ddb,yue2023resshift,lin2024diffbir}.
Palette~\cite{saharia2022palette} trains a diffusion model conditioned on degraded images.
Other approaches reuse pretrained diffusion priors: DEFT~\cite{denker2024deft} learns a conditional $h$-transform while keeping the unconditional model fixed, and Deep Data Consistency~\cite{chen2026ddc} learns data-consistency updates for few-step restoration.
Outside diffusion, restoration methods use noise-level maps~\cite{zhang2018ffdnet,guo2019cbdnet}, combine learned priors with known forward operators~\cite{zhang2020usrnet,aggarwal2019modl,zhang2022dpir}, or handle multiple degradations with one model~\cite{li2022airnet,potlapalli2023promptir}.
InvFusion~\cite{elata2025invfusion} incorporates degradation operators into the denoiser's internal computations, enabling a single trained diffusion model to handle multiple inverse problems.

\paragraph{Exact posterior denoising.}
EPS~\cite{mammadov2026eps} reformulates linear Gaussian inverse problems as denoising at a measurement-conditioned query with an analytically known anisotropic covariance.
It demonstrates that a single denoiser can serve multiple inverse problems.
Building on this formulation, we apply the full normalized covariance to backbone features and use the known measurement geometry to guide direct supervision of selected image modes during post-training.

\section{Problem Setup}
\label{sec:background}

\paragraph{Linear Gaussian inverse problems.}
We aim to recover an unknown image $x_0\in\mathbb R^d$, drawn from an image distribution $p$, from measurements
\begin{equation}
y=Ax_0+\eta,
\qquad
\eta\sim\mathcal N(0,R),
\label{eq:measurement}
\end{equation}
where $A$ is the known linear operator and $R\succ0$ specifies the Gaussian measurement-noise covariance.
Deblurring, super-resolution, and inpainting all take this form, with $A$ representing convolution, downsampling, or pixel masking.
The diffusion state can be expressed in additive-noise coordinates as $z_t=x_0+\sigma_t\epsilon$, where $\epsilon\sim\mathcal N(0,I)$ is independent of both $x_0$ and $\eta$ and $\sigma_t$ increases with diffusion time $t$.
A measurement-conditioned diffusion solver then uses both $z_t$ and $y$ to estimate the clean image.

\paragraph{Exact posterior denoising.}
Conditioned on $x_0$, the diffusion state $z_t$ and the measurement $y$ are independent Gaussian observations.
Exact Posterior Score (EPS)~\cite{mammadov2026eps} combines them into a single denoising query
\begin{equation}
\begin{aligned}
\mu_t&=\Sigma_t\left(\sigma_t^{-2}z_t+A^\top R^{-1}y\right),\\
\Sigma_t&=\left(\sigma_t^{-2}I+A^\top R^{-1}A\right)^{-1},
\end{aligned}
\label{eq:eps-query}
\end{equation}
which satisfies $\mu_t\mid x_0\sim\mathcal N(x_0,\Sigma_t)$.
For a fixed measurement model and diffusion time,
the query retains all information about $x_0$
contained in $z_t$ and $y$.
Recovering the posterior mean from these two observations therefore reduces to denoising $\mu_t$ under the known covariance $\Sigma_t$.
Let $D_p^\Sigma(\mu)=\mathbb E_p[x_0\mid\mu]$ denote the ideal denoiser for $\mu=x_0+n$, where $n\sim\mathcal N(0,\Sigma)$ is independent of $x_0$.
The desired conditional mean then satisfies
\begin{equation}
\mathbb E[x_0\mid z_t,y]
=D_p^{\Sigma_t}(\mu_t).
\label{eq:eps-denoiser}
\end{equation}
The learned denoiser aims to approximate this conditional mean.
To compare the effective Gaussian corruption of
the EPS query with the original diffusion noise,
we define the normalized covariance
\begin{equation}
\Gamma_t=\frac{\Sigma_t}{\sigma_t^2}
=\left(I+\sigma_t^2A^\top R^{-1}A\right)^{-1}.
\label{eq:gamma}
\end{equation}
Its eigenvalues lie in $(0,1]$ and describe the fraction of diffusion noise variance remaining along each eigenvector after incorporating the measurement.
They equal one in directions unobserved by $A$ and approach zero in strongly constrained directions.
The average effective noise variance is $\bar\sigma_t^2=\operatorname{tr}(\Sigma_t)/d$.
We refer to $\Gamma_t$ as the measurement geometry of the query.

\paragraph{The geometry of common operators.}
The structure of $\Gamma_t$ depends on the measurement operator.
For pixel masking with binary mask $m_i\in\{0,1\}$ and white measurement noise $R=\sigma_y^2I$, it is diagonal in pixel space:
\begin{equation}
\Gamma_t=\operatorname{diag}\!\left(\frac{1}{1+m_i\,\sigma_t^2/\sigma_y^2}\right).
\label{eq:gamma-mask}
\end{equation}
Its entries equal one at missing pixels and $\sigma_y^2/(\sigma_y^2+\sigma_t^2)$ at observed pixels, so the diagonal fully describes the covariance structure.
For circular blur with the same white measurement noise and kernel frequency response $a(\omega)$, $\Gamma_t$ is diagonal in the Fourier basis $F$:
\begin{equation}
\Gamma_t=F^{*}\operatorname{diag}\bigl(\gamma_t(\omega)\bigr)F,
\qquad
\gamma_t(\omega)=\frac{1}{1+\sigma_t^2|a(\omega)|^2/\sigma_y^2}.
\label{eq:gamma-blur}
\end{equation}
Its pixel-space diagonal is constant, equal to the average of $\gamma_t(\omega)$ across frequencies.
A pixel-wise variance map therefore captures the full covariance structure of masking but only an average of the frequency-dependent structure of blur.

\paragraph{Learning a shared denoiser.}
A pretrained unconditional diffusion model is trained to approximate $D_p^{vI}$, the denoiser for isotropic Gaussian noise with scalar variance $v$.
For inverse problems, Eq.~\eqref{eq:eps-denoiser} instead requires a shared model to approximate $D_p^{\Sigma_t}$ across the covariances induced by different operators, measurement noise levels, and diffusion times.
EPS provides direct supervision for this task: sampling a clean image $x_0$, an operator, a measurement, and a diffusion state yields the query $\mu_t$ and its known covariance $\Sigma_t$, paired with the target $x_0$.
These training pairs define a supervised post-training task for a single denoiser across different measurement geometries.
\section{Method}
\label{sec:method}

\begin{figure*}[t]
\centering
\resizebox{\textwidth}{!}{%
\def\P{figures/fig1/}\setlength{\fboxsep}{0pt}\setlength{\fboxrule}{.3pt}
\begin{tikzpicture}[
  font=\footnotesize,
  >={Latex[length=1.8mm,width=1.4mm]},
  box/.style={draw=black!70,rounded corners=2pt,align=flush center,inner sep=3pt,fill=white,line width=.5pt},
  gbox/.style={box,fill=black!4,draw=black!55},
  rbox/.style={box,draw=rone,fill=rone!8,line width=.9pt},
  ebox/.style={box,draw=eone,fill=eone!8,line width=.9pt},
  arr/.style={->,line width=.7pt,draw=black!65},
  rarr/.style={->,line width=.9pt,draw=rone},
  earr/.style={->,line width=.9pt,draw=eone},
  img/.style={inner sep=0pt,draw=black!60,line width=.4pt},
  tl/.style={font=\scriptsize,inner sep=1pt},
]
\node[gbox,text width=1.0cm] (root) at (0.35,0) {Known\\ $A,\ R$};
\node[gbox,text width=1.85cm] (q) at (2.3,0) {\textbf{EPS query}\\ $\mu_t$ from $y,z_t$};
\node[gbox,text width=1.85cm] (gam) at (2.3,1.62) {EPS covariance\\ $\Gamma_t$};
\node[ebox,inner sep=2pt] (U) at (2.3,-1.68) {%
  \begin{tabular}{@{}c@{\hspace{3pt}}c@{\hspace{3pt}}c@{}}
  \multicolumn{3}{c}{\textbf{Mode selection} $U$}\\[1pt]
  \fbox{\includegraphics[width=0.5cm]{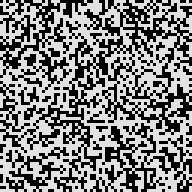}} & \fbox{\includegraphics[width=0.5cm]{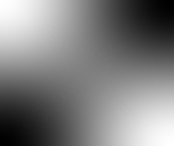}} &
  \fbox{\includegraphics[width=0.5cm]{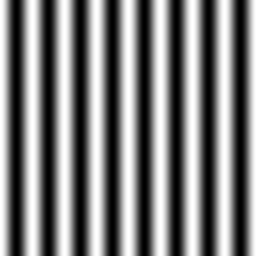}}\\[-1pt]
  {\scriptsize random} & {\scriptsize box} & {\scriptsize motion}
  \end{tabular}};
\draw[arr] (root) -- (q);
\node[tl,black!60,anchor=north] at (U.south) {operator + reference statistics};
\draw[arr] (root.north) |- (gam.west);
\draw[arr] (root.south) |- (U.west);

\newcommand{\slab}[4]{%
  \fill[black!#4,draw=black!55,line width=.35pt] (#1,-#2) rectangle ++(#3,2*#2);
  \fill[black!#4!white!70!black!40,draw=black!55,line width=.35pt] (#1,#2) -- ++(0.16,0.12) -- ++(#3,0) -- ++(-0.16,-0.12) -- cycle;
  \fill[black!#4!black!25,draw=black!55,line width=.35pt] (#1+#3,-#2) -- ++(0.16,0.12) -- ++(0,2*#2) -- ++(-0.16,-0.12) -- cycle;}
\slab{4.5}{0.8}{0.2}{8}\slab{4.95}{0.7}{0.24}{10}\slab{5.45}{0.52}{0.28}{12}\slab{6.0}{0.36}{0.3}{14}
\slab{6.55}{0.36}{0.3}{14}\slab{7.1}{0.52}{0.28}{12}\slab{7.6}{0.7}{0.24}{10}\slab{8.05}{0.8}{0.2}{8}
\foreach \a/\b in {4.7/4.95,5.19/5.45,5.73/6.0,6.3/6.55,6.85/7.1,7.38/7.6,7.84/8.05}
  \draw[black!50,line width=.4pt,->] (\a,0) -- (\b,0);
\draw[black!35,line width=.4pt,dashed,->] (5.07,0.8) to[out=60,in=120] (7.72,0.8);
\draw[black!35,line width=.4pt,dashed,->] (5.59,0.62) to[out=60,in=120] (7.24,0.62);
\node[tl,black!60] at (5.7,-1.12) {pretrained U-Net};
\draw[arr] (q) -- (4.5,0) node[midway,above,tl] {at $\bar\sigma_t$};
\node[box,minimum width=0.7cm] (F) at (9.0,0) {$F_\theta$};
\draw[arr] (8.41,0) -- (F);

\node[rbox,text width=3.95cm] (r1) at (6.55,1.62) {\textbf{Geometry-aware computation}\\[1pt] $h\leftarrow h+W_{\uparrow}\,\Gamma_t\,W_{\downarrow}h$};
\draw[rarr] (8.12,0.95) -- (8.12,0.95 |- r1.south) node[midway,left,tl,rone] {$h$};
\draw[rarr] (8.33,0.95 |- r1.south) -- (8.33,0.98);
\draw[rarr] (gam.east) -- (gam.east -| r1.west) node[pos=0.45,above,tl,rone] {full $\Gamma_t$};

\node[ebox,text width=3.95cm] (head) at (6.55,-1.68) {\textbf{Geometry-guided mode learning}\\[1pt] head $m_\phi\in\mathbb R^{r}$, $r\le 24$};
\draw[earr,dashed] (7.25,-0.62) -- (7.25,-0.62 |- head.north) node[midway,right,tl,eone] {stop-grad};
\draw[earr] (U.east) -- (head.west);

\coordinate (encL) at (4.5,0); \coordinate (decR) at (9.4,0);
\begin{scope}[on background layer]
\node[fit=(r1)(head)(encL)(decR),fill=black!2,draw=black!35,dashed,rounded corners=4pt,inner sep=5pt,inner ysep=11pt,yshift=4pt] (shared) {};
\end{scope}
\node[tl,black!60,anchor=north east] at ($(shared.north east)+(-0.05,-0.02)$) {\textbf{Shared post-trained model}};

\node[box,line width=1pt,inner sep=4pt] (fu) at (13.3,-0.14) {\textbf{Orthogonal fusion}\quad
  \normalsize $\widehat D=(I-UU^\top)F_\theta+\textcolor{eone}{U m_\phi}$};
\draw[arr,line width=.8pt] (F) -- (F -| fu.west);
\draw[earr] (head.east) -- (9.75,-1.68) -- (9.75,-0.85) -| ($(fu.south)+(1.35,0)$);

\begin{scope}[shift={(10.0,1.6)}]
\node[img] (gm) at (1.45,0) {\includegraphics[width=1.1cm]{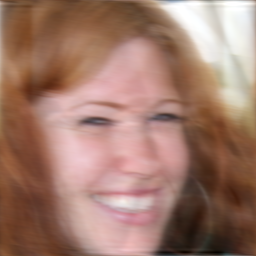}};
\node[img,draw=rone,line width=1pt] (gu) at (3.75,0) {\includegraphics[width=1.1cm]{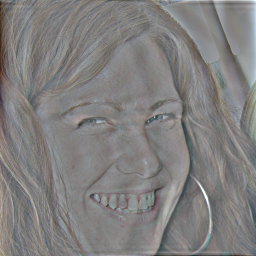}};
\node[img,draw=black,line width=.8pt] (gx) at (6.0,0) {\includegraphics[width=1.1cm]{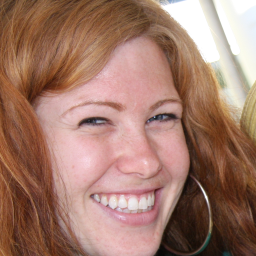}};
\node at ($(gm.east)!0.5!(gu.west)$) {$+$}; \node at ($(gu.east)!0.5!(gx.west)$) {$=$};
\node[tl,anchor=north,align=center] at (gm.south) {strongly measured\\[1.5pt] $(I-\Gamma_t)\,x$};
\node[tl,anchor=north,align=center,rone] at (gu.south) {weakly measured\\[1.5pt] $\Gamma_t\,x$};
\node[tl,anchor=north,align=center] at (gx.south) {image\\[1.5pt] $x$};
\end{scope}
\begin{scope}[on background layer]
\node[fit={(9.9,0.4) (16.7,2.3)},fill=rone!4,draw=rone!60,dashed,rounded corners=3pt,inner sep=0pt] (insR) {};
\end{scope}
\node[tl,rone,anchor=south west,font=\scriptsize\bfseries] at (insR.north west) {Example: motion blur, frequency weighting by $\Gamma_t$};
\draw[rone!60,dashed,line width=.5pt] (r1.east) -- (insR.west |- r1.east);

\begin{scope}[shift={(10.0,-1.92)}]
\node[img] (ry) at (0.8,0) {\includegraphics[width=1.1cm]{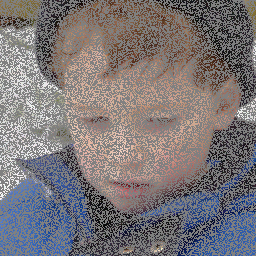}};
\node[img] (rb) at (2.75,0) {\includegraphics[width=1.1cm]{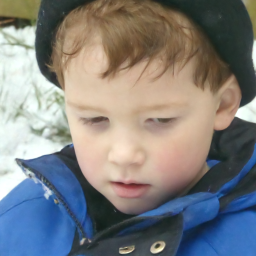}};
\node[draw=eone,line width=1pt,inner sep=1.5pt,rounded corners=1.5pt] (rh) at (4.55,0) {\includegraphics[width=0.7cm]{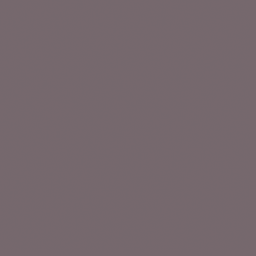}};
\node[img,draw=black,line width=.8pt] (ro) at (6.0,0) {\includegraphics[width=1.1cm]{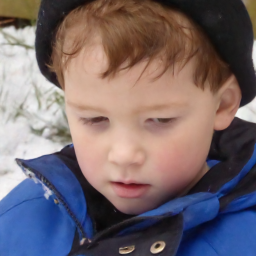}};
\node at ($(rb.east)!0.5!(rh.west)$) {$+$}; \node at ($(rh.east)!0.5!(ro.west)$) {$=$};
\node[tl,anchor=north] at (ry.south) {measurement $y$};
\node[tl,anchor=north,align=center] at (rb.south) {detail\\[1.5pt] $(I-UU^\top)F_\theta$};
\node[tl,anchor=north,align=center,eone] at (rh.south |- rb.south) {global color\\[1.5pt] $U m_\phi$};
\node[tl,anchor=north,align=center] at (ro.south) {output\\[1.5pt] $\widehat D$};
\end{scope}
\begin{scope}[on background layer]
\node[fit={(9.9,-3.17) (16.7,-1.17)},fill=eone!4,draw=eone!60,dashed,rounded corners=3pt,inner sep=0pt] (insE) {};
\end{scope}
\node[tl,eone,anchor=south west,font=\scriptsize\bfseries] at (insE.north west) {Example: random mask, final sampling step};
\end{tikzpicture}%
}

\caption{Overview of geometry-conditioned post-training.
EPS constructs the denoising query $\mu_t$ and normalized
covariance $\Gamma_t$ from the known measurement model
and diffusion state.
A geometry-aware residual branch applies the full
covariance to U-Net features, while a dedicated head
learns to recover image content along selected modes
from backbone features and measurement information
under direct supervision.
Orthogonal fusion combines the backbone prediction
outside the selected modes with the head prediction
within them.
The motion-blur example (blue) illustrates the
frequency-dependent action of $\Gamma_t$, while the
random-mask example (orange) shows, at the final
sampling step, the head prediction within the selected
modes and the backbone prediction outside them.
The post-trained network is shared across operators.}

\label{fig:overview}
\end{figure*}

\subsection{Adapting the pretrained denoiser}
\label{sec:adapt}

EPS provides an exact conditional denoising target through
\cref{eq:eps-denoiser}.
Following EPS~\cite{mammadov2026eps}, we sample clean images, operators, and diffusion times, 
then generate noisy measurements and diffusion states to form training pairs.
We train a clean-image predictor $D$ with the EPS regression
objective
\begin{equation}
\mathcal L_{\mathrm{EPS}}(D)
=\mathbb E\left[
\frac{\|D(\mu_t;y,A,R,\sigma_t)-x_0\|_2^2}
{d\,\sigma_t^2}
\right],
\label{eq:loss-eps}
\end{equation}

To initialize $D$ from an unconditional pretrained diffusion
model, we adapt the EPS query to the model's noise
parameterization.
We use the average effective noise variance
$\bar\sigma_t^2=\operatorname{tr}(\Sigma_t)/d$,
which matches the mean squared corruption per image
dimension.
For our variance-preserving pretrained models, the network
receives $\mu_t/\sqrt{1+\bar\sigma_t^2}$ at the diffusion
timestep corresponding to $\bar\sigma_t$.
We also provide the measurement as additional input channels,
resizing it to the image resolution when necessary.
Following EPS~\cite[App.~D.1]{mammadov2026eps},
we append $\operatorname{diag}(\Gamma_t)$ as an auxiliary
input.
The added input weights are initialized at zero, preserving
the pretrained model's prediction at initialization.

Multi-operator fine-tuning with this interface and
\cref{eq:loss-eps} gives our \emph{EPS-FT} baseline.
Our method retains the same pretrained initialization and
incorporates the full covariance into feature computation,
together with direct supervision of selected image modes.

\subsection{Geometry-aware computation}
\label{sec:r1}

The scalar noise level and covariance diagonal summarize
the effective corruption in the EPS query, but do not
generally capture its directional structure.
Since the full covariance $\Gamma_t$ is known, we
incorporate its linear action directly into the
backbone's feature computation.
We introduce a lightweight residual branch near the
end of the full-resolution decoder, which updates
the features $h$ as
\begin{equation}
h \leftarrow h+W_{\uparrow}\,\Gamma_t\,(W_{\downarrow}h),
\label{eq:branch}
\end{equation}
where $W_{\downarrow}$ and $W_{\uparrow}$ are learned
$1\times1$ convolutions that reduce and restore the
feature width.
For the operators considered here, the same spatial
action of $\Gamma_t$ is applied independently to each
intermediate feature map.
For example, in super-resolution, this operation
preserves components in the null space of the
downsampling operator while attenuating directions
constrained by the low-resolution measurement.

The covariance action is determined by the known measurement model, 
while the network learns how to use the resulting features to predict the clean image.
We initialize $W_{\uparrow}$ at zero, so the branch
initially leaves the pretrained backbone unchanged.

\subsection{Selecting image modes}
\label{sec:modes}

The EPS regression objective supervises the entire image,
but some inverse problems provide additional structure about
which image quantities are worth learning explicitly.
We use this structure to select a small set of image modes
for dedicated supervision, while their clean-image values
remain learned from data.

We represent the selected modes by
$U=[u_1,\ldots,u_r]\in\mathbb R^{d\times r}$,
with $U^\top U=I_r$.
Each mode places a unit-norm spatial pattern in one
color channel.
To illustrate, consider random-mask inpainting.
Let $b_i=1$ indicate a missing pixel and $b_i=0$ an
observed pixel.
Write $n_m$ and $n_o$ for the numbers of missing and
observed pixels, with $n=n_m+n_o$ and $\bar b=n_m/n$.
For a clean-image channel $x_c$, let
$\bar x_c$ denote its global mean and
$\Delta_c=\bar x_{c,m}-\bar x_{c,o}$ the mean difference
between missing and observed pixels.
Writing $\tilde b=b-\bar b\mathbf 1$, we construct
\begin{equation}
s_{\mathrm{mean}}=\frac{\mathbf 1}{\sqrt n},
\quad
s_{\mathrm{mean}}^\top x_c=\sqrt n\,\bar x_c.
\label{eq:mask-mean}
\end{equation}
\begin{equation}
s_{\mathrm{contrast}}=\frac{\tilde b}{\|\tilde b\|_2},
\quad
s_{\mathrm{contrast}}^\top x_c
=\sqrt{\frac{n_mn_o}{n}}\,\Delta_c.
\label{eq:mask-contrast}
\end{equation}
These orthogonal modes capture the global color mean
and the difference between the two regions.
Applying them to the RGB channels gives 6 modes.

For box inpainting, we select the missing-region mean
and 5 low-order discrete cosine transform (DCT) patterns,
giving 18 modes.
For motion blur, we select sine and cosine patterns at
4 Fourier frequencies with the highest conditional
variances under a Gaussian reference estimated from
training images, giving 24 modes.
For Gaussian blur and super-resolution, we select no
dedicated modes and use the backbone prediction.
Detailed mode constructions are provided in the
supplementary material.

\subsection{Geometry-guided mode learning}
\label{sec:head}

For the modes selected in \cref{sec:modes}, we introduce
a dedicated prediction head that learns their clean-image
values from backbone features and measurement information.
Let $F_\theta$ denote the clean-image prediction of the
backbone with the geometry-aware branch introduced in
\cref{sec:r1}, and let $m_\phi\in\mathbb R^r$ denote the
head's prediction of $U^\top x_0$.
We combine the two predictions by assigning the selected
modes to the head and the remaining image components
to the backbone,
\begin{equation}
\widehat D_{\theta,\phi}
=(I-UU^\top)F_\theta+Um_\phi,
\label{eq:mode-fusion}
\end{equation}
where $U^\top U=I_r$ ensures that
$U^\top\widehat D_{\theta,\phi}=m_\phi$.
The backbone prediction is preserved in the
orthogonal complement of $\operatorname{span}(U)$.

Recovering the selected modes requires combining the image
information learned by the backbone with the constraints
imposed by the measurement.
For each mode, the head extracts two summaries of the
decoder features: their projection onto the spatial
pattern and a weighted average over its support.
It also reads the EPS query and backbone prediction
projected onto that mode, $u^\top\mu_t$ and
$u^\top F_\theta$, together with the covariance-weighted
projections $u^\top\Gamma_t\mu_t$ and
$u^\top\Gamma_t F_\theta$.
These statistics provide information about how the known
measurement geometry transforms the query and backbone
prediction.
For inpainting, we also provide a measurement-derived
context estimate, computed from the EPS query by giving
greater weight to reliably observed pixels.
A small multilayer perceptron (MLP) combines these inputs,
using learned gates to incorporate estimates from the
query and measured context into the backbone's mode
predictions.
The head also predicts an auxiliary variance used
during training.

The head is parameterized as a residual correction
to the backbone's mode predictions $U^\top F_\theta$.
Its output layer is initialized at zero, giving
$m_\phi=U^\top F_\theta$ and
$\widehat D_{\theta,\phi}=F_\theta$ at initialization.
During training, we stop gradients through the backbone
features and predictions supplied to the head, so the
head's losses do not backpropagate through these inputs
into the backbone.
Consequently, the EPS regression gradient reaches the
backbone only through the orthogonal complement of 
$\operatorname{span}(U)$, while the head learns the selected
modes.

\begin{table*}[t]
\centering
\small
\setlength{\tabcolsep}{5pt}
\begin{tabular}{l c cccc >{\hspace{4pt}}c ccc}
\toprule
& & \multicolumn{4}{c}{FFHQ} & \multicolumn{4}{c}{ImageNet}\\
\cmidrule(lr){3-6}\cmidrule(l){7-10}
Method & NFE & PSNR$\uparrow$ & LPIPS$\downarrow$ & Time (s)$\downarrow$ & Train GPU-h & PSNR$\uparrow$ & LPIPS$\downarrow$ & Time (s)$\downarrow$ & Train GPU-h\\
\midrule
DDRM~\cite{kawar2022ddrm} & 20 & 28.97 & 0.132 & 0.44 & 0 & 25.73 & 0.238 & 1.28 & 0 \\
DiffPIR~\cite{zhu2023diffpir} & 20 & 29.58 & 0.131 & 0.47 & 0 & 26.34 & 0.232 & 1.35 & 0 \\
FAST-DIPS~\cite{kim2026fastdips} & 50/75 & 29.75 & 0.139 & 1.66 & 0 & 26.01 & 0.264 & 4.46 & 0 \\
DAPS~\cite{zhang2025daps} & 100 & 28.31 & 0.155 & 4.73 & 0 & 25.28 & 0.257 & 9.04 & 0 \\
$\Pi$GDM~\cite{song2023pigdm} & 100 & 29.52 & 0.086 & 3.57 & 0 & 25.76 & 0.150 & 11.89 & 0 \\
DPS~\cite{chung2023dps} & 1000 & 26.56 & 0.142 & 36.66 & 0 & 22.89 & 0.322 & 120.98 & 0 \\
\midrule
EPS-FT & 5 & 29.36 & 0.119 & 0.11 & 12.2 & 27.13 & 0.176 & 0.32 & 44.5 \\
EPS-FT & 20 & 30.34 & 0.088 & 0.44 & 12.2 & 27.42 & 0.138 & 1.29 & 44.5 \\
\midrule
\rowcolor{gray!12}Ours (1M) & 5 & 30.58 & 0.108 & 0.15 & 4.9 & 27.62 & 0.173 & 0.36 & 16.0 \\
\rowcolor{gray!12}Ours & 5 & \textbf{31.12} & 0.100 & 0.15 & 14.1 & \textbf{28.16} & 0.159 & 0.36 & 47.6 \\
\rowcolor{gray!12}Ours & 20 & 30.88 & \textbf{0.082} & 0.61 & 14.1 & 27.68 & \textbf{0.131} & 1.42 & 47.6 \\
 
\bottomrule
\end{tabular}
\caption{Restoration quality and cost on the common
benchmark.
PSNR and LPIPS are averaged equally across five
operator families.
Inference time includes operator computations,
and Train GPU-h excludes prior pretraining.
FAST-DIPS uses 50 evaluations for blur and 75
for super-resolution and inpainting.
Ours (1M) is an earlier checkpoint from the same
training run.
Per-family results are in the supplementary material.}
\label{tab:main}
\end{table*}

\begin{figure*}[t]
\centering
\includegraphics[width=\textwidth]{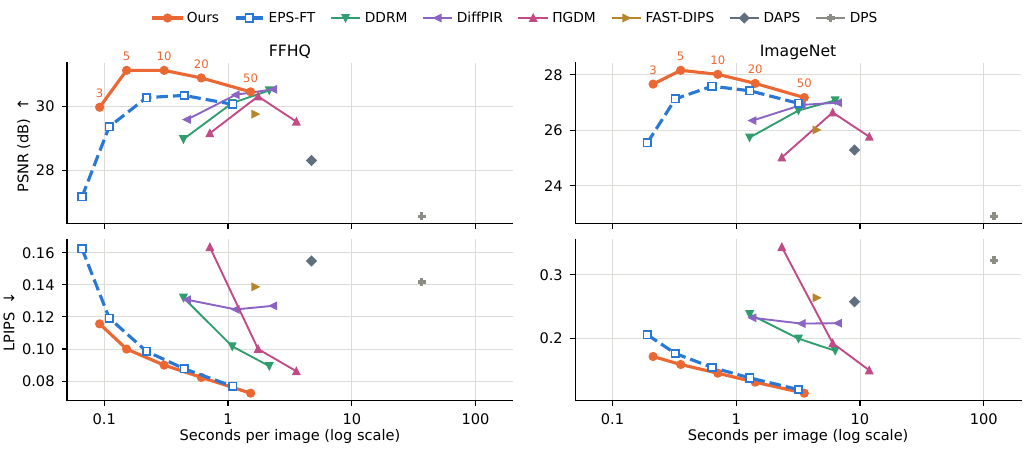}
\caption{Restoration quality versus online inference time
on the common benchmark.
Family-average PSNR (top) and LPIPS (bottom) are shown
for FFHQ (left) and ImageNet (right).
Time is measured per image with batch size 1 on
an MI300A (log scale), including operator computations.
Ours and EPS-FT use 3, 5, 10, 20, and 50 denoiser
evaluations, while training-free solvers use their
evaluated sampling budgets with fixed hyperparameters.
Labels on our PSNR curves indicate denoiser evaluations.
Online time excludes the one-time post-training cost.}
\label{fig:quality-time}
\end{figure*}

\subsection{Joint post-training and sampling}
\label{sec:training}

The orthogonal output decomposition in \cref{eq:mode-fusion}
separates the EPS regression loss into errors within and
outside the selected modes,
\begin{equation}
\begin{aligned}
\mathcal L_{\mathrm{EPS}}(\widehat D_{\theta,\phi})
=\mathbb E\Bigg[\frac{1}{d\,\sigma_t^2}
\Big(&\|(I-UU^\top)(F_\theta-x_0)\|_2^2\\
&+\|m_\phi-U^\top x_0\|_2^2
\Big)\Bigg].
\end{aligned}
\label{eq:loss-eps-decomp}
\end{equation}
The first term measures the backbone's prediction error
outside the selected modes, and the second measures the
head's error within them.
Together with the stop-gradient in \cref{sec:head},
this decomposition routes the backbone's EPS gradients
through $I-UU^\top$, while the head receives direct
supervision of the selected modes.

We additionally train the head with a variance-weighted
loss on the true clean-image mode values,
\begin{equation}
\mathcal L_{\mathrm{mode}}
=\mathbb E\left[\frac{1}{r}\sum_{j=1}^{r}
\left(
\frac{(u_j^\top x_0-m_j)^2}{v_j}
+\log v_j
\right)\right].
\label{eq:mode-nll}
\end{equation}
Here $m_j$ and $v_j>0$ are the predicted mean and
auxiliary variance for mode $u_j$.
The learned variance provides an adaptive scale for
supervising the mode predictions, while only the
predicted means contribute to the restored image.
We jointly minimize
$\mathcal L_{\mathrm{EPS}}(\widehat D_{\theta,\phi})
+\mathcal L_{\mathrm{mode}}$.
The mode loss updates only the head, while the backbone
is trained through the projected EPS loss.
When no modes are selected, the mode loss is omitted
and the prediction reduces to $F_\theta$.

\begin{figure*}[t]
\centering
\includegraphics[width=\textwidth]{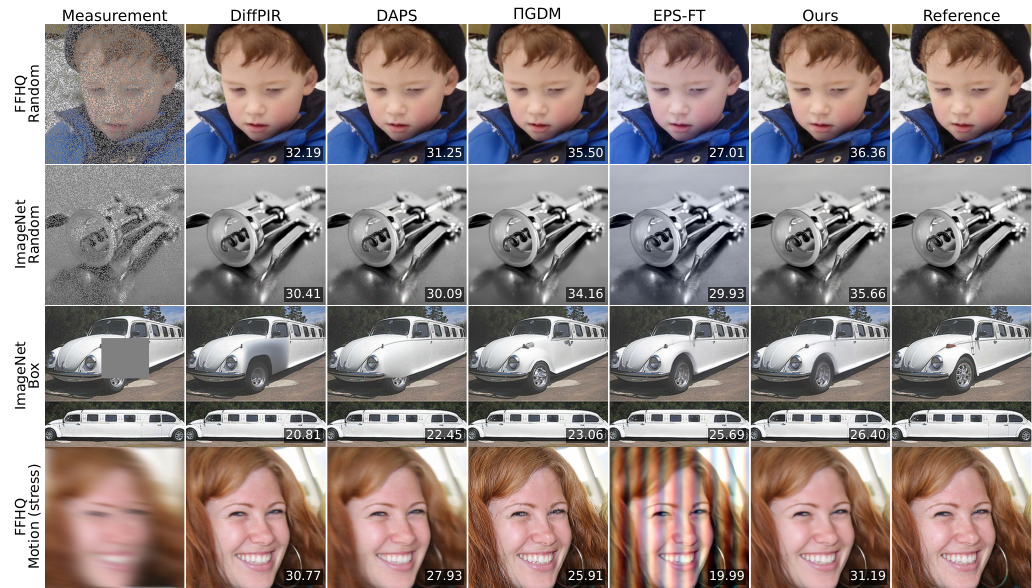}
\caption{Qualitative restoration comparisons.
The first three rows show random-mask and box-mask
inpainting on the common benchmark.
The last row shows a motion-blur stress case
with weakly measured Fourier components.
Our model corrects the color shifts visible in
EPS-FT's random-mask restorations and suppresses
the stripes in the motion-blur example.
Post-trained models use 5 denoiser evaluations, and
training-free solvers use the budgets in \cref{tab:main}.
Numbers indicate PSNR (dB) for each displayed image.
Additional cases and selection details are provided
in the supplementary material.}
\label{fig:method-recovery}
\end{figure*}

At inference time, we use DDPM ancestral sampling with 5 or 20 denoiser evaluations 
on evenly spaced timesteps from the original diffusion schedule~\cite{nichol2021improved}.
At each step, we compute $\mu_t$ from the current
diffusion state and measurement, and $\Gamma_t$ from
the known operator, noise model, and diffusion time.
The clean-image prediction is given by
\cref{eq:mode-fusion}.
The jointly post-trained model, summarized in
\cref{fig:overview}, is reused across operator
families within each image domain.

\section{Experiments}
\label{sec:experiments}

\subsection{Setup}
\label{sec:setup}

\paragraph{Priors and training.}
We start from unconditional pretrained ADM diffusion
models~\cite{dhariwal2021adm} for FFHQ~\cite{karras2019stylegan}
(released with DPS~\cite{chung2023dps}) and
ImageNet~\cite{deng2009imagenet} at $256\times256$ resolution.
We post-train a separate model for each dataset, sharing
one checkpoint across the five operator families.
We use FFHQ images 0--59{,}999 and the ImageNet training
split for post-training.
Training samples uniformly from five operator families:
motion blur (kernel sizes 31--91), Gaussian blur
(standard deviations 0.5--5), bicubic super-resolution
($\times2,4,8$), random-mask inpainting (30--90\% missing),
and box-mask inpainting (side lengths 32--160 pixels).
The measurement-noise standard deviation $\sigma_y$ is
sampled log-uniformly from $[0.01,0.1]$.
We use Adam~\cite{kingma2015adam} with learning rates
$10^{-4}$ for the backbone and $10^{-3}$ for the mode head,
batch size 64, and an exponential moving average.
Each model sees 3 million training images, requiring
14.1 GPU-hours for FFHQ and 47.6 GPU-hours for ImageNet
on a single AMD MI300A.

\paragraph{Comparison methods.}
We compare our checkpoints after 3 million images with EPS-FT trained
on the same number of images, using the same
pretrained priors and operator distribution.
EPS-FT uses the measurement and covariance-diagonal
inputs without the geometry-aware feature branch or
mode head.
We also compare against six training-free solvers:
DDRM~\cite{kawar2022ddrm},
DiffPIR~\cite{zhu2023diffpir},
FAST-DIPS~\cite{kim2026fastdips},
DAPS~\cite{zhang2025daps},
$\Pi$GDM~\cite{song2023pigdm},
and DPS~\cite{chung2023dps}.
They use the same pretrained priors and measurements,
with fixed solver configurations and no tuning on
the evaluation benchmark.

\paragraph{Evaluation.}
The common benchmark contains 70 operator configurations,
14 per family, with 64 images per configuration.
We use a separate development set for learning curves
and ablations.
We report family-average PSNR and learned perceptual image patch similarity (LPIPS)~\cite{zhang2018lpips}
at 5 and 20 denoiser evaluations for the post-trained
models, with five-step PSNR as the primary quality measure.
We also measure batch-1 inference time on one MI300A.
All evaluation images come from FFHQ identifiers
60{,}000--69{,}999 or the ImageNet validation set,
and were unseen during both prior pretraining and
post-training.

\subsection{Restoration quality and online cost}
\label{sec:main}

With 5 denoiser evaluations, our method achieves
a family-average PSNR of 31.12\,dB on FFHQ and
28.16\,dB on ImageNet, taking 0.15 and 0.36 seconds
per image, respectively
(\cref{tab:main,fig:quality-time}).
At the same post-training exposure of 3 million images,
it improves over EPS-FT by 1.76\,dB on FFHQ
(95\% CI: [1.65, 1.88]) and 1.03\,dB on ImageNet
(95\% CI: [0.89, 1.17]).
Even after seeing only 1 million training images,
our 5-step checkpoints outperform EPS-FT trained
for 3 million images by 1.22\,dB on FFHQ and
0.49\,dB on ImageNet at 5 evaluations.
They also exceed EPS-FT at 20 evaluations in PSNR
by 0.24\,dB and 0.20\,dB, respectively,
while using only 40\% and 36\% of its post-training
GPU-hours and roughly one-third of its
20-step online inference time.

Against the six training-free solvers, our method
achieves 1.4--4.6\,dB higher family-average PSNR
on FFHQ and 1.8--5.3\,dB on ImageNet at the
inference budgets reported in \cref{tab:main},
while taking less time per image than any of them.
Even at 100 steps, DDRM and DiffPIR trail our
5-step model by approximately 0.6\,dB on FFHQ
and at least 1.1\,dB on ImageNet, while taking
14--19 times longer (\cref{fig:quality-time}).

The largest PSNR gains over EPS-FT occur in
random-mask inpainting, reaching 6.33\,dB on
FFHQ and 4.05\,dB on ImageNet at 5 evaluations.
Detailed results for each operator family are
provided in the supplementary material.
While 5 evaluations yield the highest PSNR for
our model, 20 evaluations improve LPIPS to
0.082 on FFHQ and 0.131 on ImageNet,
lower than all evaluated training-free settings.
Qualitative comparisons are shown in
\cref{fig:method-recovery}.

\subsection{Learning efficiency during post-training}
\label{sec:cost-curves}

Our method achieves higher restoration quality much
earlier in post-training than EPS-FT (\cref{fig:curves}).
On FFHQ, it reaches 29.48\,dB after seeing 0.25 million
training images, already exceeding the 29.38\,dB
achieved by EPS-FT after 3 million.
On ImageNet, our model reaches 27.25\,dB after 0.5 million
images, comparable to EPS-FT at 3 million (27.22\,dB).
At these quality levels, this corresponds to
12 and 6 times fewer training images on FFHQ and
ImageNet, respectively.

The advantage persists through 3 million training images.
Across operator families, the largest gains occur
in random-mask and box-mask inpainting, with
smaller improvements in motion blur
(\cref{fig:curves}).

\subsection{Ablation studies}
\label{sec:ablation}

\begin{table}[t]
\centering
\footnotesize
\setlength{\tabcolsep}{4.0pt}
\begin{tabular}{@{}lcccc@{\hspace{8pt}}c@{}}
\toprule
& Avg. & Mot. & Rnd. & Box & Weak blur\\
\midrule
EPS-FT & 28.99 & 29.36 & 26.95 & 24.92 & 21.32 \\
EPS-FT + geometry branch & 29.23 & 29.98 & 27.19 & 25.08 & 23.28 \\
EPS-FT + mode head & 30.44 & 29.48 & \textbf{32.33} & 26.68 & 30.41 \\
\textbf{Ours} & \textbf{30.57} & \textbf{30.02} & 32.09 & \textbf{26.83} & \textbf{31.16} \\
\midrule
w/o head context & 29.38 & 30.02 & 27.98 & 25.04 & 31.00 \\
w/o auxiliary mode loss & 29.15 & 29.97 & 30.07 & 21.85 & 23.66 \\
 
\bottomrule
\end{tabular}
\caption{Component ablations on the FFHQ development
set after 1M training images (5 NFE).
The intermediate variants add the geometry-aware
branch or mode head separately to EPS-FT.
The last two rows remove the head's explicit
covariance and context inputs or its auxiliary mode loss.
Values are PSNR (dB), with Avg. over five families.
The final column shows a separate motion-blur
configuration with weakly measured Fourier components.}

\label{tab:ablation}
\end{table}

\cref{tab:ablation} compares the two components
under the same post-training budget.
Adding the mode head to EPS-FT raises the five-family
average PSNR from 28.99 to 30.44\,dB.
The geometry-aware branch provides a smaller but
complementary improvement, raising the average
to 30.57\,dB.
It improves motion-blur PSNR by 0.54\,dB and
the separate weakly measured motion-blur case
by 0.75\,dB.

The head's inputs and training objective also
affect its ability to recover the selected modes.
Removing the covariance-split and measured-context
inputs reduces random-mask PSNR by 4.11\,dB.
Removing the auxiliary mode loss particularly
degrades box inpainting and the additional
motion-blur configuration.
These results highlight the roles of explicit
measurement information and the auxiliary mode loss
in learning the selected modes.

\section{Conclusion}
\label{sec:conclusion}

We presented geometry-conditioned post-training for
few-step restoration of linear inverse problems with
Gaussian measurement noise.
Building on EPS, our method uses the full normalized
covariance to guide backbone computation and assigns
selected image modes to a dedicated prediction head
under direct supervision through an orthogonal output
decomposition.
A single post-trained checkpoint serves 5 operator
families within each image domain.
On FFHQ and ImageNet, our 5-step model achieves
higher family-average PSNR than matched-exposure
EPS-FT and 6 training-free solvers at their
evaluated inference budgets, with low online
inference cost.
After seeing only 1 million training images, it
already surpasses EPS-FT trained for 3 million
images and evaluated at 20 steps in PSNR.
These results demonstrate how known measurement
geometry can help pretrained diffusion priors acquire
shared restoration capabilities more efficiently.

\section*{LLM Usage Statement}

We used OpenAI ChatGPT and Anthropic Claude as assistants.
They generated code to the authors' specifications, including the
implementation and evaluation code and the scripts that produce
tables and figures from archived experiment outputs.
They also helped edit and refine the authors' text, suggest
candidate references, check reported numbers against archived
outputs, and give reviewer-style feedback on the full manuscript.
The research ideas, method design, experimental direction and final
text are the authors' own, with the tools used for discussion and
refinement.
The authors reviewed all generated content, verified all numbers,
citations and claims, and take full responsibility for the content.

\section*{Acknowledgments}

Computations were performed on the HPC system Viper at the Max Planck Computing and Data Facility (MPCDF).

{
    \small
    \bibliographystyle{ieeenat_fullname}
    \bibliography{references}
}

\setcounter{table}{0}
\setcounter{figure}{0}
\setcounter{equation}{0}
\renewcommand{\thetable}{S\arabic{table}}
\renewcommand{\thefigure}{S\arabic{figure}}
\renewcommand{\theequation}{S\arabic{equation}}
\renewcommand{\theHtable}{S\arabic{table}}
\renewcommand{\theHfigure}{S\arabic{figure}}
\renewcommand{\theHequation}{S\arabic{equation}}
\makeatletter
\setlength{\@fptop}{0pt}
\setlength{\@dblfptop}{0pt}
\makeatother
\clearpage
\maketitlesupplementary
\appendix

This supplement gives the implementation details in \cref{sec:supp-impl}, the evaluation and timing protocols in \cref{sec:supp-protocol}, and additional quantitative results in \cref{sec:supp-results}.
Stress tests and further restorations are in \cref{sec:supp-stress,sec:supp-figures}, respectively.

\section{Implementation details}
\label{sec:supp-impl}

\subsection{Backbone interfaces}

\paragraph{Scalar interface.}
The ADM priors are variance-preserving noise predictors.
The scalar interface feeds the query $\mu_t/\sqrt{1+\bar\sigma_t^2}$ at the continuous network time corresponding to $\bar\sigma_t$, then converts the noise prediction to a clean-image prediction with coefficient $\bar\sigma_t$ (Sec.~\ref{sec:adapt}).
Continuous network time is obtained by piecewise-linear interpolation in $\log\sigma$, clamped to the native timestep range.
The lifted measurement $y_{\mathrm{lift}}/\sqrt{\sigma_{\mathrm{data}}^2+\sigma_y^2}$, with $\sigma_{\mathrm{data}}=0.5$, enters as three additional channels.
We use nearest-neighbour lifting for super-resolution and zeros at missing pixels for masks.
Three further channels repeat $\operatorname{diag}(\Gamma_t)$.
The added input weights are initialized at zero.

\paragraph{Geometry-aware branch.}
The branch reads the output of the penultimate decoder block at $256\times256$ resolution, with 128 channels for FFHQ and 256 for ImageNet.
A $1\times1$ convolution reduces the width to 8 channels, $\Gamma_t$ acts independently on each channel, and a zero-initialized $1\times1$ convolution restores the original width.
The covariance action is pixelwise for masks, diagonal in the Fourier basis for circular blur, and uses the exact thin-SVD form of the resizing operator for super-resolution.
Unlike the covariance-diagonal input, this branch
can expose directional covariance structure in
the learned features.

\subsection{Mode construction}
\label{sec:supp-modes}

Each image mode is $u=s\otimes e_c$, where $s$ is a
unit-norm spatial pattern and $e_c$ selects one color
channel.

For random-mask inpainting, we use the constant and
missing-versus-observed contrast patterns defined in
Eqs.~\eqref{eq:mask-mean} and
\eqref{eq:mask-contrast}.
In particular, with $b_i=1$ for missing pixels and
$b_i=0$ otherwise, the contrast pattern is obtained
by centering $b$ and normalizing it to unit norm.
For box inpainting, we use the normalized indicator
of the missing rectangle and five DCT-II patterns
of orders $(0,1),(1,0),(1,1),(0,2),(2,0)$,
defined within the rectangle and zero elsewhere.
These six patterns are orthonormal.

For motion blur, we select Fourier frequencies using
a Gaussian reference $\mathcal N(m,P)$ fitted to the
training images.
Here $m$ is the empirical mean image, and $P$ is
a covariance operator diagonal in the orthonormal
Fourier basis, with channel-wise spectrum
$\mathbb E|\mathrm{DFT}(x-m)|^2$.
Both statistics are estimated from 2048 images,
evenly spaced over the FFHQ adaptation split or
the ImageNet training array.

Let $\bar P(\omega)$ denote the channel-average
reference spectrum and $a(\omega)$ the Fourier
response of the blur kernel.
Assuming white measurement noise of variance
$\sigma_y^2$, we score each frequency by the
Gaussian conditional variance
\begin{equation}
v_{\mathrm{ref}}(\omega)
=
\frac{\bar P(\omega)}
{1+\bar P(\omega)|a(\omega)|^2/\sigma_y^2}.
\end{equation}
This score favors frequencies with appreciable
variation under the reference prior that remain
weakly constrained by the blur measurement.
We retain the four highest-scoring frequencies
from one half of the Fourier plane, excluding
DC and Nyquist frequencies.
Each selected frequency contributes normalized
sine and cosine patterns.

Each spatial pattern is applied separately to
the three color channels, giving 6 modes for
random masks, 18 for box masks, and 24 for
motion blur.
The resulting modes are orthonormal.
Gaussian blur and super-resolution use no
dedicated modes.
The Gaussian reference selects the motion-blur
frequencies and sets the reference scale $v_{G,u}$
of each mode (\cref{sec:supp-head}).
It does not replace the learned image prior.

\subsection{Mode-head parameterization}
\label{sec:supp-head}

\paragraph{Features and reference scale.}
Write $q=\mu_t$ and let $u=s\otimes e_c$ be a selected mode.
From the decoder features $h$ immediately before the output layer, the head forms two summaries:
the projection $a_u=\sum_i s_i h_i$ and the support-weighted mean
$b_u=\sum_i s_i^2h_i$.
Their concatenation is normalized with LayerNorm.
To express scalar inputs in comparable units, we define
\begin{equation}
v_{G,u}=
\left[
\frac{1}{u^\top Pu}
+\frac{1}{\sigma_t^2u^\top\Gamma_tu}
\right]^{-1}.
\label{eq:supp-reference-scale}
\end{equation}
Both variances in the denominator are floored at $10^{-12}$.
This scalar reference, which is used for normalization and initialization,
combines the prior variance and EPS query-noise variance projected onto the mode.

\paragraph{Measured context.}
The head also forms a context estimate from the EPS query,
giving greater weight to locations strongly constrained
by the measurement.
Let $g_i=(\operatorname{diag}\Gamma_t)_i$ and
$w=G_8*|s|$, where $G_8$ denotes circular Gaussian
smoothing with a standard deviation of 8 pixels.
We compute
\begin{equation}
\begin{aligned}
\bar q_u
&=\frac{\sum_i w_i(1-g_i)q_{ic}}
{\max\{\sum_i w_i(1-g_i),10^{-12}\}},\\
c_u&=\bar q_u\sum_i s_i,\qquad
\omega_u=\frac{\sum_i w_i(1-g_i)}
{\max\{\sum_i w_i,10^{-12}\}}.
\end{aligned}
\label{eq:supp-context}
\end{equation}
For masking, $1-g_i$ vanishes at missing pixels.
For modes supported within missing regions,
spatial smoothing extends the weighting toward
neighboring observed pixels, allowing the context
estimate to draw on measurement-constrained locations.
The coefficient $c_u$ converts this context estimate
into mode units and is nonzero only for spatial
patterns with a nonzero sum, including the constant
and hole-mean modes.
The scalar $\omega_u$ records the relative weight
assigned to measurement-constrained locations.

\paragraph{Scalar inputs.}
Writing $f_u=u^\top F_\theta$ and $q_u=u^\top q$,
the head reads $f_u/\sqrt{u^\top Pu}$ and five differences:
\begin{equation}
\begin{gathered}
q_u-f_u,\quad c_u-f_u,\quad c_u-q_u,\\
u^\top\Gamma_t(q-F_\theta),\quad
u^\top(I-\Gamma_t)(q-F_\theta),
\end{gathered}
\end{equation}
each divided by $\sqrt{v_{G,u}}$.
The first three compare the backbone prediction,
EPS query, and measured-context estimate.
The last two separate the query--backbone discrepancy
into covariance-weighted components:
$\Gamma_t$ emphasizes weakly constrained directions,
whereas $I-\Gamma_t$ emphasizes directions more
strongly constrained by the measurement.
Although these components sum to $q_u-f_u$,
providing them separately makes the known
measurement geometry explicit to the head.

Additional scalars are
$\log(u^\top\Gamma_tu)$, $\log\sigma_t$,
$\log\sigma_y$, $\log(u^\top Pu)$,
$\log v_{G,u}$, and $\omega_u$.
The scalar features undergo an $\operatorname{asinh}$
compression and are concatenated with the normalized
feature summaries and one-hot indicators of the
operator family, color channel, and mode type.

\paragraph{Mean and auxiliary variance.}
An MLP with two hidden layers of width 256 and SiLU
activations predicts residuals $\delta_u,\delta'_u$
and unconstrained gates $g_{c,u},g_{q,u}$.
Its outputs are
\begin{equation}
\begin{aligned}
m_u={}&f_u+g_{c,u}(c_u-f_u)\\
&+g_{q,u}(q_u-f_u)+\sqrt{v_{G,u}}\delta_u,\\
\log v_u={}&\log v_{G,u}
+\operatorname{clip}(\delta'_u,-30,\log4).
\end{aligned}
\label{eq:supp-head-output}
\end{equation}
The output layer is initialized at zero, giving
$m_u=f_u$ and $v_u=v_{G,u}$ at initialization.
The predicted variance is used only in the auxiliary
mode negative log-likelihood (NLL) loss during training.
Inference uses the predicted mode means.

\begin{table*}[t]
\centering
\footnotesize
\setlength{\tabcolsep}{4pt}
\begin{tabular}{@{}lc p{12.2cm}@{}}
\toprule
Method & NFE & Settings\\
\midrule
DDRM & 20 & Exact operator SVD, $\eta=0.85$, $\eta_b=1$\\
DiffPIR & 20 & $\zeta=1$, with family-specific $\lambda$ values given in the text\\
FAST-DIPS & 50 / 75 & Blur $(T,K,S)=(50,3,2)$, super-resolution and masks $(75,3,1)$, $\rho=200$, $\epsilon=0.05$\\
DAPS & 100 & 50 annealing levels with 2 ODE steps each, and the released task-specific MCMC settings\\
$\Pi$GDM & 100 & Noisy-measurement guidance, exact operator SVD, $\eta=1$\\
DPS & 1000 & DDPM with guidance scale $\zeta=0.3$ for blur and super-resolution and $0.5$ for masks\\
\bottomrule
\end{tabular}
\caption{Fixed operating points of the training-free baselines.
NFE counts denoiser evaluations.
FAST-DIPS uses family-dependent budgets.}
\label{tab:supp-baseline-settings}
\end{table*}

\subsection{Training and sampling}

\paragraph{Loss and gradient flow.}
The backbone features, query statistics, and predictions
provided to the mode head are detached.
However, the fused prediction is computed without
detaching the backbone output:
\begin{equation}
\widehat D=F_\theta+U(m_\phi-U^\top F_\theta).
\end{equation}
Consequently, the EPS regression gradient reaches the
backbone only through the orthogonal complement
$I-UU^\top$, while the head receives direct supervision
of the selected modes.
We jointly minimize the EPS regression and auxiliary
mode losses defined in
Eqs.~\eqref{eq:loss-eps} and
\eqref{eq:mode-nll}.
The auxiliary loss averages over the selected modes
of each image and is omitted when no modes are selected.
At initialization, the fused prediction equals the
backbone prediction.

\paragraph{Optimization.}
We use Adam~\cite{kingma2015adam} with
$(\beta_1,\beta_2)=(0.9,0.999)$,
$\epsilon=10^{-8}$, and no weight decay.
The learning rate is $10^{-4}$ for the backbone and
geometry interfaces and $10^{-3}$ for the mode head,
with linear warm-up over 200k training images.
The mode-head gradient norm is clipped at 5.
The effective batch size is 64 images per optimizer
step, accumulated from two micro-batches of 32
on FFHQ or four of 16 on ImageNet.
The operator family and measurement-noise level
are shared across each step, while masks are
sampled independently for each image.
Training images are sampled uniformly with replacement
and horizontally flipped with probability $1/2$.
Native diffusion timesteps are sampled uniformly
from $\{0,\ldots,999\}$.
The exponential moving average includes the mode head
and uses a half-life of $\min(500{,}000,0.05n)$ images,
where $n$ is the number of training images seen.

\paragraph{Numerical precision.}
Backbone training uses FP16 mixed precision.
The geometry-aware branch convolutions, feature
summaries, and mode-head MLP use FP32 outside autocast.
Covariance actions, reference-scale calculations,
and image-mode projections use FP64.

\paragraph{Sampling.}
We use exponential-moving-average weights and
DDPM ancestral sampling on evenly spaced timesteps
from the original 1000-step diffusion schedule.
The original schedule uses linear $\beta_t$ from
$10^{-4}$ to $0.02$.
The sampler uses the fixed-small posterior variance
of the respaced schedule.
At each step, we construct the EPS query from the
current diffusion state and measurement, evaluate
the fused prediction, and clip the resulting
clean-image estimate to $[-1,1]$ before the
ancestral update.
This clipping is applied only during sampling.

\section{Experimental protocols}
\label{sec:supp-protocol}

\subsection{Comparison methods}

\paragraph{EPS-FT.}
Our EPS-FT baseline fine-tunes the same unconditional prior
on the same five-family operator distribution using the
EPS regression loss, scalar interface, and covariance-diagonal
input, but without the geometry-aware branch or mode head.
It matches our training streams, optimizer, and exposure
schedule.
This is a shared multi-operator implementation of EPS
fine-tuning, not a reproduction of the original
per-task setup.
Both domains are evaluated at 3 million training images
on the common benchmark.

The FFHQ EPS-FT learning curve uses checkpoints
from a single training run.
For ImageNet, the points at 0.1, 0.25, and
0.5 million training images come from a separate
run using the same training recipe.
The points from 1 to 3 million images come
from the original training run.

\paragraph{Training-free solvers.}
\cref{tab:supp-baseline-settings} lists the fixed
operating points used in Tab.~\ref{tab:main}.
All solvers use the same measurement operators and
pretrained priors as the post-trained models.
Configurations were fixed before common-benchmark
evaluation.
For DiffPIR, the family-specific parameters are
$\lambda=(7,7,6,0.1,50)$ on FFHQ and
$(7,20,7,7,50)$ on ImageNet, ordered as
motion blur, Gaussian blur, super-resolution,
random masks, and box masks.
DiffPIR uses the exact thin SVD of the shared
resizing operator for its super-resolution proximal
step. DDRM and $\Pi$GDM use the same operator bases.
In the additional NFE sweep, only the sampling
budget changes.

\subsection{Evaluation sets}

\paragraph{Development set.}
The development set contains 70 operator configurations
within the training ranges, 14 per family, selected by
a fixed rule, together with separate stress configurations.
It was used for model development, learning curves,
and component ablations.
Each configuration uses 64 images, one sampler seed,
and five denoiser evaluations.
Paired 95\% intervals in the component ablations
are computed from 2000 bootstrap resamples of
image identities.
These intervals reflect variation across images
for fixed checkpoints, not variation across
training runs.

\paragraph{Common benchmark.}
The common benchmark contains 70 operator configurations
within the training ranges and 14 additional configurations
outside these ranges for each domain.
All images are excluded from adaptation and development.
Tab.~\ref{tab:main} reports the
70 within-range configurations, with 64 images per
configuration.
Post-trained models are evaluated with three sampler
seeds, while training-free solvers use one.
Results give equal weight to the five operator families.
Paired 95\% intervals in the main paper are computed
as for the development set, after first averaging
over sampler seeds.

According to its authors, the FFHQ prior released
with DPS was pretrained on images 1{,}000--49{,}999,
with images 0--999 reserved for validation.
\footnote{\raggedright
\url{https://github.com/DPS2022/diffusion-posterior-sampling/issues/4}}
The ImageNet prior was trained on the ImageNet
training split~\cite{dhariwal2021adm}.
All evaluation images were unseen during both
prior pretraining and post-training.

\paragraph{Independent test set.}
We additionally evaluate on 64 new images per domain.
FFHQ images are drawn from identifiers
60{,}576--68{,}999 after excluding images used
in earlier evaluations.
ImageNet images are drawn from the validation split,
with one image per class and the same exclusion.
The set contains 70 operator configurations
following the development rule.
Motion kernels are checked against the training stream
to avoid reuse.
The evaluation protocol and primary statistic were
fixed before evaluating any models on these images.
Methods share the same measurements and two sampler
seeds.

We also evaluate 23 stress configurations, including
95\% random masks, $192\times192$ box masks,
the previously identified weak-frequency motion kernel
at two noise levels, 14 new weak-frequency motion kernels,
wide Gaussian blur ($91\times91$ kernels with standard
deviations 7, 8, and 10), and $16\times$
super-resolution at two noise levels.
The 14 new motion kernels were selected from
1000 candidates based on their measurement responses.

\begin{table*}[t]
\centering
\small
\setlength{\tabcolsep}{4pt}
\begin{tabular}{@{}l c ccccc ccc@{}}
\toprule
Method & NFE & Motion & Gauss. & SR & Rand. & Box & Avg.\ PSNR$\uparrow$ & SSIM$\uparrow$ & LPIPS$\downarrow$\\
\midrule
\multicolumn{10}{@{}l}{\emph{FFHQ}} \\
DDRM~\cite{kawar2022ddrm} & 20 & 30.60 & 31.91 & 29.32 & 27.21 & 25.81 & 28.97 & 0.847 & 0.132 \\
DiffPIR~\cite{zhu2023diffpir} & 20 & 30.20 & 31.77 & 29.89 & 29.82 & 26.23 & 29.58 & 0.824 & 0.131 \\
FAST-DIPS~\cite{kim2026fastdips} & 50/75 & 28.80 & 31.17 & 29.60 & 31.46 & 27.74 & 29.75 & 0.848 & 0.139 \\
DAPS~\cite{zhang2025daps} & 100 & 27.95 & 29.15 & 28.00 & 29.33 & 27.10 & 28.31 & 0.742 & 0.155 \\
$\Pi$GDM~\cite{song2023pigdm} & 100 & 26.83 & 30.93 & 28.92 & 32.92 & 27.99 & 29.52 & 0.847 & 0.086 \\
DPS~\cite{chung2023dps} & 1000 & 23.75 & 27.60 & 24.63 & 30.12 & 26.71 & 26.56 & 0.768 & 0.142 \\
EPS-FT & 5 & 30.18 & 33.42 & 30.40 & 27.41 & 25.39 & 29.36 & 0.869 & 0.119 \\
EPS-FT & 20 & 29.96 & 33.06 & 29.94 & 32.14 & 26.57 & 30.34 & 0.877 & 0.088 \\
Ours (1M) & 5 & 30.70 & 33.33 & 30.24 & 32.25 & 26.37 & 30.58 & 0.882 & 0.108 \\
\textbf{Ours} & 5 & 30.80 & 33.46 & 30.47 & 33.74 & 27.12 & 31.12 & 0.889 & 0.100 \\
\textbf{Ours} & 20 & 30.55 & 33.12 & 30.00 & 33.67 & 27.06 & 30.88 & 0.886 & 0.082 \\
\midrule
\multicolumn{10}{@{}l}{\emph{ImageNet}} \\
DDRM~\cite{kawar2022ddrm} & 20 & 27.46 & 28.58 & 25.53 & 23.94 & 23.15 & 25.73 & 0.761 & 0.238 \\
DiffPIR~\cite{zhu2023diffpir} & 20 & 26.78 & 28.46 & 25.82 & 26.63 & 24.05 & 26.34 & 0.753 & 0.232 \\
FAST-DIPS~\cite{kim2026fastdips} & 50/75 & 24.84 & 26.92 & 25.41 & 27.87 & 24.98 & 26.01 & 0.744 & 0.264 \\
DAPS~\cite{zhang2025daps} & 100 & 24.56 & 26.06 & 24.71 & 26.18 & 24.90 & 25.28 & 0.674 & 0.257 \\
$\Pi$GDM~\cite{song2023pigdm} & 100 & 23.39 & 27.20 & 24.91 & 28.83 & 24.49 & 25.76 & 0.760 & 0.150 \\
DPS~\cite{chung2023dps} & 1000 & 20.56 & 23.65 & 21.48 & 25.89 & 22.88 & 22.89 & 0.620 & 0.322 \\
EPS-FT & 5 & 27.03 & 30.09 & 26.52 & 26.41 & 25.57 & 27.13 & 0.804 & 0.176 \\
EPS-FT & 20 & 26.72 & 29.67 & 26.06 & 29.14 & 25.50 & 27.42 & 0.809 & 0.138 \\
Ours (1M) & 5 & 27.45 & 29.99 & 26.37 & 28.99 & 25.29 & 27.62 & 0.815 & 0.173 \\
\textbf{Ours} & 5 & 27.61 & 30.12 & 26.57 & 30.46 & 26.01 & 28.16 & 0.826 & 0.159 \\
\textbf{Ours} & 20 & 27.30 & 29.69 & 26.08 & 29.95 & 25.39 & 27.68 & 0.818 & 0.131 \\
 
\bottomrule
\end{tabular}
\caption{Per-family PSNR (dB) and family-average metrics on the common benchmark for all methods in Tab.~\ref{tab:main}. EPS-FT and Ours use 3M training images except for the explicitly marked 1M row.}
\label{tab:supp-family}
\end{table*}

\subsection{Computational cost}

Training GPU-hours sum recorded training-step times,
excluding checkpoint writing, queueing, and evaluation.
Inference time is measured on one AMD MI300A at
batch size 1 with FP32 network evaluation.
For each family, timing uses the development
configuration with the lower-median measurement-noise
level.
For super-resolution, this choice is made among
the $4\times$ configurations.
DPS uses this configuration and the next one
in noise-level order.

For each configuration, we perform one warm-up
and three timed calls on each of two images, with
device synchronization.
The six times are averaged, followed by an
equal-weight average across families.
For DPS, its two configurations are first
averaged within each family.
Timing includes the complete sampler, covariance
actions, mode computation, and operator or guidance
steps, but excludes model loading, data access,
measurement generation, and metric computation.
Restoration quality is evaluated on the common
benchmark, while timing uses representative
development configurations.
Our checkpoints after 1 and 3 million training
images have identical inference computation.
We therefore reuse the measured five-step time
of the 3-million-image checkpoint for the
1-million-image result.

\begin{table*}[t]
\centering
\small
\setlength{\tabcolsep}{3.6pt}
\begin{tabular}{@{}l ccccc cc cc cc@{}}
\toprule
& Motion & Gauss. & SR & Rand. & Box & Avg. & LPIPS & Weak blur & SR$\times$16 & Avg.\ 0.25M & Avg.\ 0.5M\\
\midrule
EPS-FT & 29.36 & 33.70 & 30.01 & 26.95 & 24.92 & 28.99 & 0.135 & 21.32 & 21.59 & 27.89 & 28.67 \\
EPS-FT + geometry branch & 29.98 & 33.77 & 30.10 & 27.19 & 25.08 & 29.23 & 0.129 & 23.28 & 21.83 & 28.55 & 28.86 \\
EPS-FT + mode head & 29.48 & 33.70 & 30.00 & 32.33 & 26.68 & 30.44 & 0.117 & 30.41 & 21.55 & 28.79 & 29.93 \\
\textbf{Ours} & 30.02 & 33.77 & 30.11 & 32.09 & 26.83 & 30.57 & 0.112 & 31.16 & 21.77 & 29.48 & 30.10 \\
\midrule
w/o head context & 30.02 & 33.77 & 30.10 & 27.98 & 25.04 & 29.38 & 0.126 & 31.00 & 21.77 & 28.56 & 29.07 \\
w/o auxiliary mode loss & 29.97 & 33.77 & 30.10 & 30.07 & 21.85 & 29.15 & 0.128 & 23.66 & 21.77 & 27.15 & 27.44 \\
 
\bottomrule
\end{tabular}
\caption{Component ablations on the FFHQ development set (5 NFE, one training run per variant, PSNR in dB, family-average LPIPS). All columns except the last two use 1M training images. Weak blur and SR$\times$16 are stress configurations excluded from the five-family average. The context ablation removes both the explicit covariance-split statistics and measured-context inputs to the head.}
\label{tab:supp-ablation}
\end{table*}

\section{Additional quantitative results}
\label{sec:supp-results}

\subsection{Results for each operator family}

\cref{tab:supp-family} expands the main comparison
with per-family PSNR and family-average PSNR,
SSIM~\cite{wang2004ssim}, and
LPIPS~\cite{zhang2018lpips}.
At five denoiser evaluations, the gains over
EPS-FT are most pronounced in inpainting,
with consistent improvements in motion deblurring.
Increasing the sampling budget from 5 to 20 evaluations
improves LPIPS for both post-trained models.
For Ours, five evaluations give higher family-average
PSNR than 20.

\begin{table*}[t]
\centering
\scriptsize
\setlength{\tabcolsep}{2.4pt}
\begin{tabular}{@{}l cccccccc@{}}
\toprule
Effect & Motion & Gauss. & SR & Rand. & Box & Avg. & Weak blur & SR$\times$16\\
\midrule
Geometry branch, no mode head & \begin{tabular}{@{}c@{}}+0.62\\[-1pt]{\tiny [0.60, 0.65]}\end{tabular} & \begin{tabular}{@{}c@{}}+0.07\\[-1pt]{\tiny [0.06, 0.08]}\end{tabular} & \begin{tabular}{@{}c@{}}+0.09\\[-1pt]{\tiny [0.08, 0.10]}\end{tabular} & \begin{tabular}{@{}c@{}}+0.24\\[-1pt]{\tiny [0.18, 0.30]}\end{tabular} & \begin{tabular}{@{}c@{}}+0.16\\[-1pt]{\tiny [0.11, 0.22]}\end{tabular} & \begin{tabular}{@{}c@{}}+0.24\\[-1pt]{\tiny [0.22, 0.26]}\end{tabular} & \begin{tabular}{@{}c@{}}+1.96\\[-1pt]{\tiny [1.68, 2.25]}\end{tabular} & \begin{tabular}{@{}c@{}}+0.24\\[-1pt]{\tiny [0.20, 0.29]}\end{tabular} \\
Geometry branch, with mode head & \begin{tabular}{@{}c@{}}+0.54\\[-1pt]{\tiny [0.52, 0.56]}\end{tabular} & \begin{tabular}{@{}c@{}}+0.07\\[-1pt]{\tiny [0.07, 0.08]}\end{tabular} & \begin{tabular}{@{}c@{}}+0.11\\[-1pt]{\tiny [0.10, 0.12]}\end{tabular} & \begin{tabular}{@{}c@{}}$-$0.24\\[-1pt]{\tiny [$-$0.26, $-$0.23]}\end{tabular} & \begin{tabular}{@{}c@{}}+0.16\\[-1pt]{\tiny [0.13, 0.18]}\end{tabular} & \begin{tabular}{@{}c@{}}+0.13\\[-1pt]{\tiny [0.12, 0.14]}\end{tabular} & \begin{tabular}{@{}c@{}}+0.74\\[-1pt]{\tiny [0.63, 0.87]}\end{tabular} & \begin{tabular}{@{}c@{}}+0.23\\[-1pt]{\tiny [0.18, 0.27]}\end{tabular} \\
Mode head, no geometry branch & \begin{tabular}{@{}c@{}}+0.12\\[-1pt]{\tiny [0.10, 0.14]}\end{tabular} & \begin{tabular}{@{}c@{}}0.00\\[-1pt]{\tiny [0.00, 0.00]}\end{tabular} & \begin{tabular}{@{}c@{}}$-$0.01\\[-1pt]{\tiny [$-$0.01, $-$0.01]}\end{tabular} & \begin{tabular}{@{}c@{}}+5.38\\[-1pt]{\tiny [4.91, 5.86]}\end{tabular} & \begin{tabular}{@{}c@{}}+1.76\\[-1pt]{\tiny [1.49, 2.07]}\end{tabular} & \begin{tabular}{@{}c@{}}+1.45\\[-1pt]{\tiny [1.32, 1.58]}\end{tabular} & \begin{tabular}{@{}c@{}}+9.10\\[-1pt]{\tiny [8.28, 9.94]}\end{tabular} & \begin{tabular}{@{}c@{}}$-$0.04\\[-1pt]{\tiny [$-$0.04, $-$0.03]}\end{tabular} \\
Mode head, with geometry branch & \begin{tabular}{@{}c@{}}+0.04\\[-1pt]{\tiny [0.03, 0.05]}\end{tabular} & \begin{tabular}{@{}c@{}}0.00\\[-1pt]{\tiny [0.00, 0.00]}\end{tabular} & \begin{tabular}{@{}c@{}}+0.01\\[-1pt]{\tiny [0.01, 0.01]}\end{tabular} & \begin{tabular}{@{}c@{}}+4.90\\[-1pt]{\tiny [4.43, 5.32]}\end{tabular} & \begin{tabular}{@{}c@{}}+1.75\\[-1pt]{\tiny [1.49, 2.03]}\end{tabular} & \begin{tabular}{@{}c@{}}+1.34\\[-1pt]{\tiny [1.22, 1.46]}\end{tabular} & \begin{tabular}{@{}c@{}}+7.88\\[-1pt]{\tiny [6.97, 8.83]}\end{tabular} & \begin{tabular}{@{}c@{}}$-$0.06\\[-1pt]{\tiny [$-$0.07, $-$0.05]}\end{tabular} \\
 
\bottomrule
\end{tabular}
\caption{Paired PSNR effects (dB) at 1M training images on the FFHQ development set, with 95\% image-bootstrap intervals. Each effect compares two models in \cref{tab:supp-ablation} that differ only in the named component.}
\label{tab:supp-ablation-delta}
\end{table*}

\subsection{Component ablations and learning dynamics}

\cref{tab:supp-ablation} extends the FFHQ ablation
results in Tab.~\ref{tab:ablation} with per-family metrics and earlier checkpoints.
\cref{tab:supp-ablation-delta} reports paired
component effects with confidence intervals.
The geometry-aware branch improves motion
deblurring, while the mode head contributes
most strongly to inpainting and weak-frequency
blur.
Their combination achieves the highest
five-family average in the FFHQ ablation.
Removing the covariance-split and measured-context
inputs to the head substantially reduces its
inpainting performance.

\paragraph{Auxiliary supervision.}
\cref{tab:supp-mode-loss-dynamics} examines a variant
that retains the mode head and output decomposition
but removes the auxiliary mode loss.
Its effect varies across restoration tasks.
On random masks, the PSNR deficit decreases from
8.32\,dB after 0.5 million training images to
almost zero after 2 million.
In contrast, substantial deficits remain for
box masks and the weak-frequency blur case.
The auxiliary objective therefore affects both
how quickly different modes are learned and
their recovery quality within the evaluated
training budget.

\begin{table}[t]
\centering
\footnotesize
\setlength{\tabcolsep}{4pt}
\begin{tabular}{@{}lrrrr@{}}
\toprule
Images & Avg. & Rand. & Box & Weak blur\\
\midrule
0.5M & $-$2.66 & $-$8.32 & $-$4.93 & $-$7.50 \\
1M & $-$1.41 & $-$2.02 & $-$4.98 & $-$7.50 \\
1.5M & $-$1.09 & $-$0.36 & $-$5.04 & $-$7.90 \\
2M & $-$0.47 & $-$0.01 & $-$2.26 & $-$8.05 \\
 
\bottomrule
\end{tabular}
\caption{Effect of removing the auxiliary mode loss over training, measured as PSNR without the loss minus Ours (dB). Both models use the same head architecture and output decomposition. FFHQ development set, five evaluations, one training run per variant.}
\label{tab:supp-mode-loss-dynamics}
\end{table}

\begin{table*}[t]
\centering
\small
\setlength{\tabcolsep}{2.4pt}
\begin{tabular}{@{}l ccccc cc @{\hspace{6pt}} ccccc cc@{}}
\toprule
& \multicolumn{7}{c}{FFHQ} & \multicolumn{7}{c}{ImageNet}\\
\cmidrule(lr){2-8}\cmidrule(l){9-15}
Method & Motion & Gauss. & SR & Rand. & Box & Avg. & LPIPS & Motion & Gauss. & SR & Rand. & Box & Avg. & LPIPS\\
\midrule
\multicolumn{15}{@{}l}{\emph{Reference EPS-FT checkpoint (3M)}} \\
EPS-FT & 30.45 & 33.62 & 30.53 & 27.13 & 25.93 & 29.53 & 0.124 & 27.20 & 30.01 & 26.32 & 26.24 & 25.91 & 27.13 & 0.179 \\
\midrule
\multicolumn{15}{@{}l}{\emph{Training run 1 (3M in both domains)}} \\
EPS-FT + geometry branch & 31.06 & 33.65 & 30.60 & 27.66 & 26.35 & 29.86 & 0.119 & 27.75 & 30.03 & 26.35 & 26.14 & 25.93 & 27.24 & 0.175 \\
\textbf{Ours} & 31.07 & 33.65 & 30.60 & 33.81 & 27.72 & 31.37 & 0.104 & 27.77 & 30.03 & 26.36 & 30.25 & 26.40 & 28.16 & 0.163 \\
\midrule
\multicolumn{15}{@{}l}{\emph{Training run 2 (FFHQ 3M, ImageNet 2M)}} \\
EPS-FT + geometry branch & 31.06 & 33.65 & 30.60 & 27.58 & 26.21 & 29.82 & 0.119 & 27.70 & 29.99 & 26.31 & 25.81 & 25.70 & 27.10 & 0.180 \\
\textbf{Ours} & 31.07 & 33.65 & 30.60 & 33.85 & 27.69 & 31.37 & 0.106 & 27.72 & 30.00 & 26.31 & 30.03 & 26.19 & 28.05 & 0.165 \\
 
\bottomrule
\end{tabular}
\caption{Restoration quality on the independent
test set across training runs (5 NFE, per-family
PSNR in dB and family-average PSNR and LPIPS).
Ours and EPS-FT + geometry branch are separately
post-trained using matched training streams
within each run.
The reference EPS-FT checkpoints are those
used in Tab.~\ref{tab:main}
and are evaluated on the same test images,
operator configurations, and two sampler seeds.
All checkpoints use 3 million training images
except the second ImageNet run, which uses 2 million.}
\label{tab:supp-heldout}
\end{table*}

\subsection{Inference-time mode subsets}

We examine how much of the learned correction
is attributable to individual mode groups.
\cref{tab:supp-mode-subsets} selectively disables
mode-head corrections at every sampling step
without retraining the model.
The \emph{None} setting uses the backbone prediction
from the same jointly trained checkpoint.
It is not a separately trained baseline.

For random-mask and box-mask inpainting,
the constant and hole-mean modes recover nearly
all of the full mode-head improvement.
The weak-frequency blur case is similarly dominated
by the first selected Fourier frequency, including
its sine and cosine components.
In contrast, the effect of mode selection on
ordinary motion kernels is small.
These results show that the mode-head contribution
is concentrated in a small number of directions,
whose importance depends on the measurement operator.

\begin{table}[t]
\centering
\scriptsize
\setlength{\tabcolsep}{3pt}
\begin{tabular}{@{}lcccc@{}}
\toprule
Family (set 1 / set 2) & None & Set 1 & Set 2 & All\\
\midrule
\multicolumn{5}{@{}l}{\emph{FFHQ (3M)}} \\
Random (constant / contrast) & 26.54 & 33.58 & 27.78 & 33.58 \\
Box (hole mean / DCT) & 25.31 & 27.54 & 25.36 & 27.63 \\
Motion (1 / 2 freq.) & 30.06 & 30.10 & 30.11 & 30.12 \\
Weak blur s353 (1 / 2 freq.) & 23.62 & 31.36 & 31.37 & 31.37 \\
\midrule
\multicolumn{5}{@{}l}{\emph{ImageNet (3M)}} \\
Random (constant / contrast) & 25.05 & 30.39 & 25.71 & 30.43 \\
Box (hole mean / DCT) & 22.74 & 26.26 & 22.78 & 26.33 \\
Motion (1 / 2 freq.) & 26.89 & 26.93 & 26.94 & 26.95 \\
Weak blur s353 (1 / 2 freq.) & 20.47 & 28.07 & 28.20 & 28.21 \\
 
\bottomrule
\end{tabular}
\caption{Inference-time mode subsets on the development set (5 NFE, one sampler seed, PSNR in dB, 14 configurations per family and the weak-blur kernel). Constant, contrast and hole-mean subsets each contain 3 modes, the DCT subset contains 15, and one or two motion frequencies give 6 or 12 modes. All uses the complete 6, 18 or 24 modes. Both domains use the final 3M checkpoints.}
\label{tab:supp-mode-subsets}
\end{table}

\subsection{Independent test results across training runs}

We evaluate two post-training runs on an
independent test set to assess the consistency
of restoration quality across runs.
At five denoiser evaluations, the first run of
Ours improves family-average PSNR over EPS-FT
by 1.84\,dB on FFHQ and 1.03\,dB on ImageNet
(\cref{tab:supp-heldout}).

Across the two runs, Ours achieves the same
family-average PSNR of 31.37\,dB on FFHQ.
On ImageNet, the corresponding results are
28.16 and 28.05\,dB.
The second ImageNet run ends after 2 million
training images, compared with 3 million
for the first run.
The table also includes the matched
geometry-branch baselines to assess the
additional contribution of mode learning.

\section{Stress tests}
\label{sec:supp-stress}

We further evaluate restoration on challenging
measurement configurations using independent test
images (\cref{tab:supp-stress}).
Mode learning is particularly beneficial for motion
kernels with weakly measured Fourier frequencies.
On 14 new kernels selected for this property,
Ours improves over EPS-FT by 3.86\,dB on FFHQ
and 3.01\,dB on ImageNet.
Compared with EPS-FT + geometry branch, the
additional gains are 1.64 and 1.72\,dB, respectively.
The previously identified kernel s353 from
Tab.~\ref{tab:ablation}
shows a similar pattern on new test images.
Severe random-mask and box-mask inpainting
also show substantial improvements.

\begin{table}[t]
\centering
\scriptsize
\setlength{\tabcolsep}{3pt}
\begin{tabular}{@{}lrrr@{\hspace{6pt}}rrr@{}}
\toprule
& \multicolumn{3}{c}{FFHQ}
& \multicolumn{3}{c}{ImageNet}\\
\cmidrule(lr){2-4}\cmidrule(l){5-7}
Group (configs) & EPS-FT & +Geom. & Ours
                & EPS-FT & +Geom. & Ours\\
\midrule
Weak-freq.\ motion (14) & 25.19 & 27.41 & 29.05 & 22.14 & 23.44 & 25.16 \\
Motion s353 (2) & 20.96 & 25.18 & 29.23 & 17.75 & 19.32 & 25.63 \\
Random 95\% (1) & 13.62 & 13.73 & 22.98 & 13.62 & 13.72 & 22.01 \\
Box 192 (1) & 14.27 & 14.34 & 16.80 & 14.27 & 14.19 & 16.07 \\
Gauss.\ 91 (3) & 24.41 & 24.76 & 24.76 & 19.29 & 19.27 & 18.64 \\
SR$\times$16 (2) & 21.50 & 22.37 & 22.38 & 16.88 & 18.03 & 17.57 \\
 
\bottomrule
\end{tabular}
\caption{Restoration PSNR (dB) on stress operators
using the independent test images (5 NFE, first training
run, two sampler seeds).
+Geom.\ denotes EPS-FT + geometry branch.
All models use 3 million training images.
Numbers in parentheses give the number of operator
configurations.
The 14 new weak-frequency motion kernels were
selected from 1000 candidates using only their
measurement responses, independently of the
restoration results.
}
\label{tab:supp-stress}
\end{table}

\begin{figure*}[t]
\centering
\includegraphics[width=\linewidth]{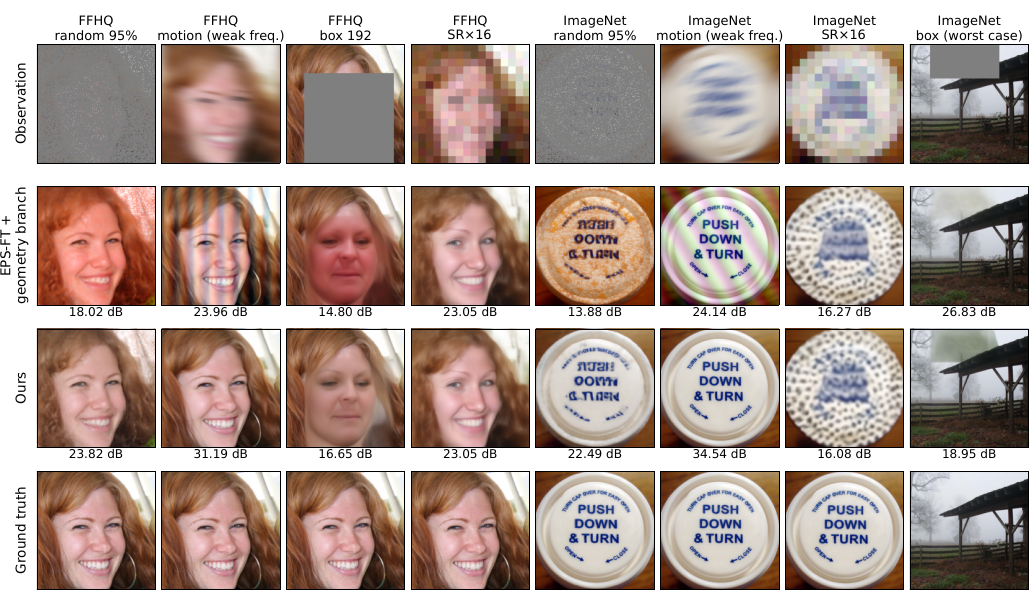}
\caption{Restorations on independent test images
under challenging measurement conditions
(5 NFE, first training run).
The examples include operator-selected stress
cases and the worst ImageNet box-mask case.
EPS-FT + geometry branch and Ours were trained
using matched training streams.}
\label{fig:supp-recovery}
\end{figure*}

The gains are not uniform across stress conditions.
On ImageNet, Ours is 0.65\,dB below EPS-FT and
0.63\,dB below EPS-FT + geometry branch under
wide Gaussian blur.
Under $16\times$ super-resolution, it improves over
EPS-FT by 0.69\,dB but remains 0.46\,dB below
EPS-FT + geometry branch.
These families have no dedicated modes, so their
differences arise from the jointly trained backbone.
Some box-mask restorations also retain visible
color shifts despite the improvement in average PSNR,
as in the worst ImageNet case in \cref{fig:supp-recovery}.

\section{Additional restorations}
\label{sec:supp-figures}

The first three rows of
Fig.~\ref{fig:method-recovery}
were selected from a fixed pool of 20
common-benchmark cases.
For each operator family and domain, one
representative configuration and two images
were fixed before inspecting restoration results.
The main-paper examples were chosen to illustrate
visible restoration errors, using the image with
the larger PSNR gain over EPS-FT within each
selected family and domain.

\begin{figure*}[p]
\centering
\includegraphics[width=\linewidth]{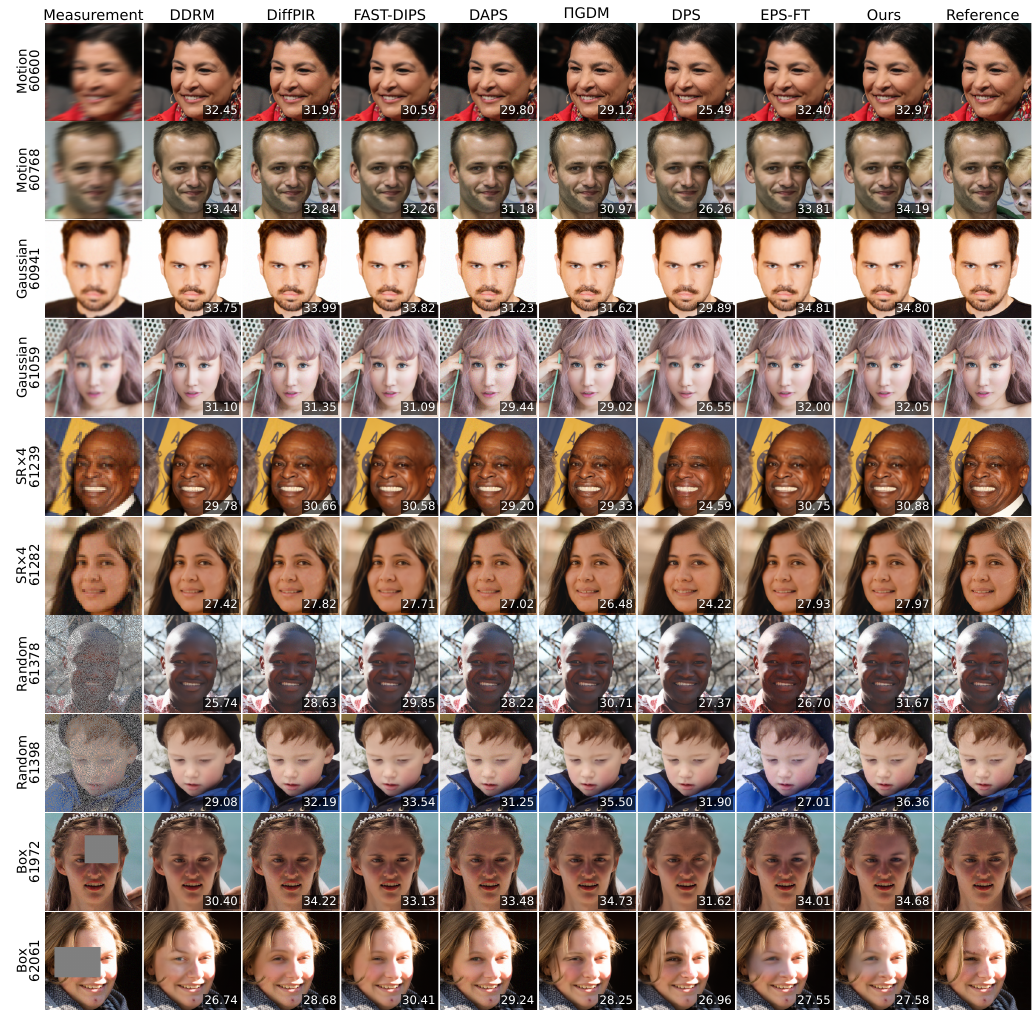}
\caption{All ten fixed FFHQ cases on the common benchmark (row label: family and image index). Post-trained models use five steps, and training-free solvers use the evaluation counts of Tab.~\ref{tab:main}. PSNR in dB.}
\label{fig:supp-gallery-ffhq}
\end{figure*}

\begin{figure*}[p]
\centering
\includegraphics[width=\linewidth]{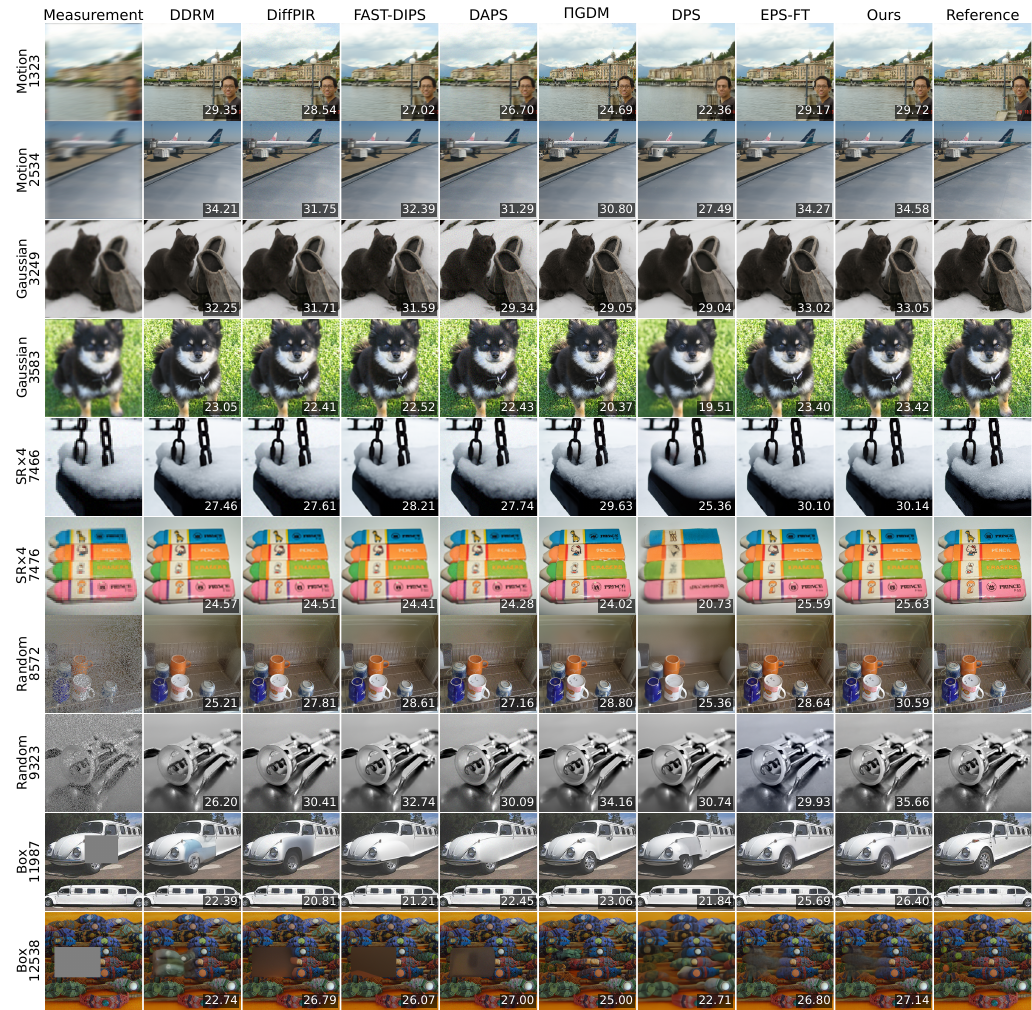}
\caption{All ten fixed ImageNet cases on the common benchmark, as in \cref{fig:supp-gallery-ffhq}.}
\label{fig:supp-gallery-imagenet}
\end{figure*}

All 20 cases are shown in
\cref{fig:supp-gallery-ffhq,fig:supp-gallery-imagenet}.
Reconstructions use sampler seed 9201, and PSNR
is reported for each displayed image.
For motion and Gaussian blur, the displayed
measurement is $A^\top y$, and for super-resolution
it is $y$ upsampled by nearest-neighbour interpolation.

\begin{figure*}[t]
\centering
\includegraphics[width=\linewidth]{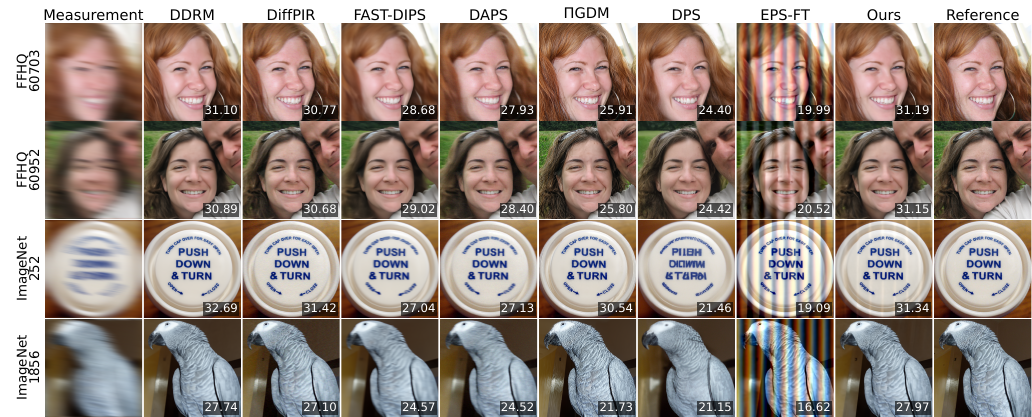}
\caption{The motion kernel with weakly measured low frequencies (s353) on four independent test images (row label: domain and image index). Post-trained models use five steps, and training-free solvers use the evaluation counts of Tab.~\ref{tab:main}, with DPS at 1000 steps. PSNR in dB.}
\label{fig:supp-gallery-s353}
\end{figure*}

The motion kernel in the last row of
Fig.~\ref{fig:method-recovery}
is s353, also used for the weak-blur ablation
in Tab.~\ref{tab:ablation}.
\cref{fig:supp-gallery-s353} shows this kernel
on four independent test images, two per domain.
The image identities were fixed before evaluating
restoration quality.

EPS-FT exhibits stripe artifacts on all four
images, while our model largely suppresses them.
DDRM and DiffPIR also recover these images well.
Both achieve higher PSNR than Ours on the first
ImageNet example.
The main-paper example uses the first FFHQ image,
selected before evaluating EPS-FT and the
training-free solvers on this kernel.

\end{document}